\documentclass[twoside,11pt]{article}
\usepackage[preprint]{jmlr2e}
\usepackage[T1]{fontenc}
\usepackage[utf8]{inputenc}
\usepackage{mathptmx}
\usepackage{amsmath,array,booktabs,microtype,placeins,bm}
\hypersetup{hidelinks,pdfauthor={Yiqian Liang}}
\hypersetup{pdftitle={FR-Score: The Context-Dependent Decision Value of Prediction-Error Interactions in Visual World-Model Planning}}
\ShortHeadings{FR-Score: Context-Dependent Decision Value}{Liang}
\firstpageno{1}
\jmlrheading{}{}{}{}{}{}{Yiqian Liang}
\begin{document}
\title{FR-Score: The Context-Dependent Decision Value of Prediction-Error Interactions in Visual World-Model Planning}
\author{\name Yiqian Liang \email yiqian111@126.com\\
\addr University of Cambridge, Cambridge, United Kingdom.}
\maketitle
\begin{abstract}%
Evaluation of visual world-model planners increasingly considers physical action selection alongside prediction accuracy, but predictions affect multiple score terms, obscuring what drives selection. We propose FR-Score, a fixed-recipient score-intervention framework isolating the scalar interaction between menu-shared and candidate-relative prediction errors with candidate actions and the remaining score fixed. Its Decompose--Intervene--Diagnose design separates these errors, applies deletion, reassignment, background substitution, transport, and residual-direction interventions, and measures ranking, selected physical cost, and harmful winner changes. On MetaWorld Push, predicted-endpoint scoring outperforms executed-endpoint scoring. On Pick Place, same-state transport achieves positive interaction fidelity and lower selected costs than baseline and wrong-state controls. Deletion or reassignment worsens selection; background substitution reverses the interaction's effect. Same-state transport partly retains interaction value without reproducing its ranking. A prespecified Reach test confirms JEPA's residual-direction contribution beyond matched energy (\ensuremath{\geq}0.5 mm). Frozen score summaries help predict harmful winner changes, though improvement over a constant predictor is model dependent. A separate planning-time reranker improves open-loop Push cost by 1.733--2.263 mm, but closed-loop gains (\mbox{0.606--0.636~mm}) remain below the 1 mm practical threshold. These offline diagnostics show that score fidelity, action ranking, and selected physical cost require separate evaluation, and endpoint-replacement effects are task dependent.
\end{abstract}
\begin{keywords}
decision alignment, prediction error, score intervention, world-model planning, world models
\end{keywords}

\section{Introduction}

Visual world-model planners such as DINO-WM and JEPA-WMs select actions by comparing predicted future representations with a goal. Their decisions depend not only on predicting endpoints but also on how the scoring metric ranks candidate actions by physical consequence. Lower prediction error need not produce a better ranking. On fixed, locally generated MetaWorld Push menus, replacing predicted endpoints with encoded execution outcomes led to higher-cost selected actions under the same goal-distance metric. This task-dependent reversal motivates a specific question: which prediction-induced score contribution improves physical action selection, and under what conditions?

The distinction between predictive accuracy and decision quality is established in model-based control and decision-focused learning. In controlled factored-gridworld experiments, total prediction error is only weakly associated with planning success (Spearman \ensuremath{\rho} = \ensuremath{-}0.25), whereas error measured only on decision-relevant state dimensions is strongly predictive (\ensuremath{\rho} = \ensuremath{-}0.84) (Wang et al., 2026c). Sufficiency for world-model planning has also been formalized as a hierarchy of mechanism, response, and decision requirements: good planning need not preserve every physical distinction required for accurate prediction (Wei et al., 2026). For error decomposition, Dueling World Models separates shared and action-relative predictions (Li et al., 2026), while Min et al. (2026) investigate center--response errors and matched donors. These studies jointly point to a question that remains underexamined: within an already fixed planner score, how does a single scalar score term change the physical action that is ultimately selected? This question differs from asking what a representation should preserve, and from asking how total error should be allocated. It requires a controlled intervention on the score itself.

Under a quadratic goal-distance score, prediction error can be separated into a menu-shared mean and candidate-relative deviations, whose interaction contributes one scalar to each candidate score. Deletion, reassignment, and transfer interventions isolate its decision effect while retaining the recipient actions, goal, physical outcomes, and remaining score. Because constructing the interaction requires encoded executed endpoints, these interventions are offline diagnostics rather than planning-time corrections. Simulator task cost independently evaluates each selected action. Recent closed-loop world-model evaluation uses task success rather than visual quality as the primary metric, exposing a separation between visual fidelity and embodied utility (Zhang et al., 2026). The fixed-recipient framework here is complementary to such benchmarks: a closed-loop benchmark answers whether a planner is better, whereas a score intervention answers which score component is driving the difference.

Our main contributions are threefold:

\begin{itemize}
\item We propose FR-Score, a fixed-recipient score-intervention framework. For any quadratic, finite-candidate planner score, it decomposes prediction error into a menu-shared mean and candidate-relative deviations, isolating the scalar interaction between them and enabling controlled intervention while holding candidate actions, the goal, and the remaining score fixed.
\item We establish a Decompose--Intervene--Diagnose architecture with systematic validation. Through five interventions---deletion, reassignment, background substitution, same-state transport, and residual-direction tests---it shows on MetaWorld Push, Pick Place, and Reach that the interaction's decision value depends on candidate binding and the receiving score background; same-state transport retains part of that value, and a prespecified Reach test confirms a JEPA residual-direction contribution beyond matched energy.
\item We separate three evaluation dimensions: score fidelity, action ranking, and selected physical cost. We show that predicted-endpoint scoring can outperform executed-endpoint scoring, that frozen score summaries help predict harmful winner changes (though improvement over a constant predictor is model dependent), and that offline diagnostics, planning-time reranking, and closed-loop evaluation answer distinct questions and should be reported separately.
\end{itemize}

\section{Related Work}

\subsection{Visual World-Model Planning}

Visual planners score candidate actions through predicted representations. DINO-WM plans with pretrained DINOv2 features (Oquab et al., 2024; Zhou et al., 2025), while JEPA-WMs study how representation, prediction, training, and optimization choices affect planning success (Terver et al., 2026). LeWorldModel instead learns its joint-embedding representation and predictor end to end (Maes et al., 2026). Temporal Straightening regularizes latent trajectory curvature (Wang et al., 2026d), and AnisoWM changes the training-time covariance to shape the induced metric (Kang et al., 2026). These studies investigate the construction and use of world models. Our question concerns the decision effects of a particular score contribution with model checkpoints and scoring metrics fixed.

Closed-loop evaluation has recently emerged as a complementary direction. World-in-World compares world models under a closed-loop protocol where task success, rather than visual quality, is the primary metric (Zhang et al., 2026). This benchmark exposes a separation between visual fidelity and embodied utility that offline score analysis alone cannot reveal. Our fixed-recipient framework is complementary: a closed-loop benchmark answers whether a planner is better, whereas a score intervention answers which score component is driving the difference. In this sense, the two evaluation levels address distinct questions and should be reported together.

\subsection{Prediction Quality and Decision Alignment}

Prediction error and decision quality need not agree. Objective mismatch in model-based control (Lambert et al., 2020), value equivalence (Grimm et al., 2020), and decision-focused learning to rank (Mandi et al., 2022) address this distinction from different perspectives. Recent work sharpens the gap. In controlled factored-gridworld experiments, total prediction error is only weakly associated with planning success, whereas error measured only on decision-relevant state dimensions is strongly predictive (Wang et al., 2026c). Sufficiency for world-model planning has also been formalized as a hierarchy of mechanism, response, and decision requirements, clarifying that good planning need not preserve every physical distinction required for accurate prediction (Wei et al., 2026).

In latent world models, Decision-Metric Alignment relates representation distortion, prediction error, and candidate margins to physical-cost rankings (Wang et al., 2026a). Action-Consequence Alignment penalizes misleading prediction-error advantages (Wang et al., 2026b), while D-JEPA learns decision-relevant relations among candidate futures (Liu et al., 2026). A Control Theory of Predictability characterizes the gap between data-averaged prediction error and planning cost under planner-reachable distributions (You et al., 2026), and Monotone Planning Costs trains latent models to improve candidate cost ordering (Chahe et al., 2026). These approaches analyze or target decision alignment through prediction, training, or control theory. The present analysis instead evaluates the physical consequences of intervening on a single scalar contribution to a frozen planner's score, without proposing a new training objective or planning-time correction.

\subsection{Error Decomposition and Component Interventions}

Dueling World Models subtracts action-mean predictions to suppress common-mode distractors while retaining action-relative responses (Li et al., 2026). Min et al. (2026) decompose endpoint errors into candidate-pool centers and action-relative responses, evaluate true-future component repairs, and examine equal-norm donors. WorldModelGym compares choices on common action menus with precomputed outcomes (Reka, 2026), and the Intervention Gap compares imagined and executed interventions (Vakalis, 2026). These studies motivate separating error components and testing their decision roles.

The present work operates on the exact scalar shared--relative cross-term of a fixed quadratic goal-distance score rather than directly repairing endpoint components. Deletion and reassignment identify its candidate-bound contribution; changing the receiving score exposes a sign reversal; cross-model scalar exchange holds recipient scores fixed; and residual controls test direction beyond matched energy. This is a score-level analogue of functional interchange interventions (Geiger et al., 2021), not an intervention on an internal neural module or an explanation of how the score structure was learned. Table 1 relates these tests to their closest precedents.

\begin{table}[tbp]
\centering
\small
\setlength{\tabcolsep}{3.5pt}
\renewcommand{\arraystretch}{1.13}
\begin{tabular}{@{}>{\raggedright\arraybackslash}p{0.20000\dimexpr\linewidth-4\tabcolsep\relax}>{\raggedright\arraybackslash}p{0.39000\dimexpr\linewidth-4\tabcolsep\relax}>{\raggedright\arraybackslash}p{0.41000\dimexpr\linewidth-4\tabcolsep\relax}@{}}
\toprule
\textbf{Work} & \textbf{Object and measured consequence} & \textbf{Additional test here} \\
\midrule
Dueling World Models (Li et al., 2026) & Action-mean subtraction rejects common-mode distractors while retaining action-relative responses. & Edit the shared--relative interaction in the scalar score and measure selected physical cost. \\
Decision-Metric Alignment (Wang et al., 2026a) & Representation error, prediction error, and candidate margins are related to real-cost ordering. & Predict harmful winner changes from a frozen path/endpoint recipe on new states. \\
Min et al. (2026) & Center/response repairs test oracle value; equal-norm residual donors probe subsequent dynamics. & Transfer the scalar contribution to a distinct menu with its candidates and background score fixed. \\
WorldModelGym; Intervention Gap (Reka, 2026; Vakalis, 2026) & Shared-menu choices and imagined/executed interventions measure decision fidelity. & Exchange donor models within each fixed recipient and directly compare selected task cost. \\
\bottomrule
\end{tabular}
\caption{Related diagnostic questions and the tests added by fixed-recipient score interventions.}\label{tab:1}
\end{table}

\section{Problem Description and Architecture}

Figure 1 summarizes the controlled score interventions.

\begin{figure}[tbp]
\centering\includegraphics[width=\linewidth]{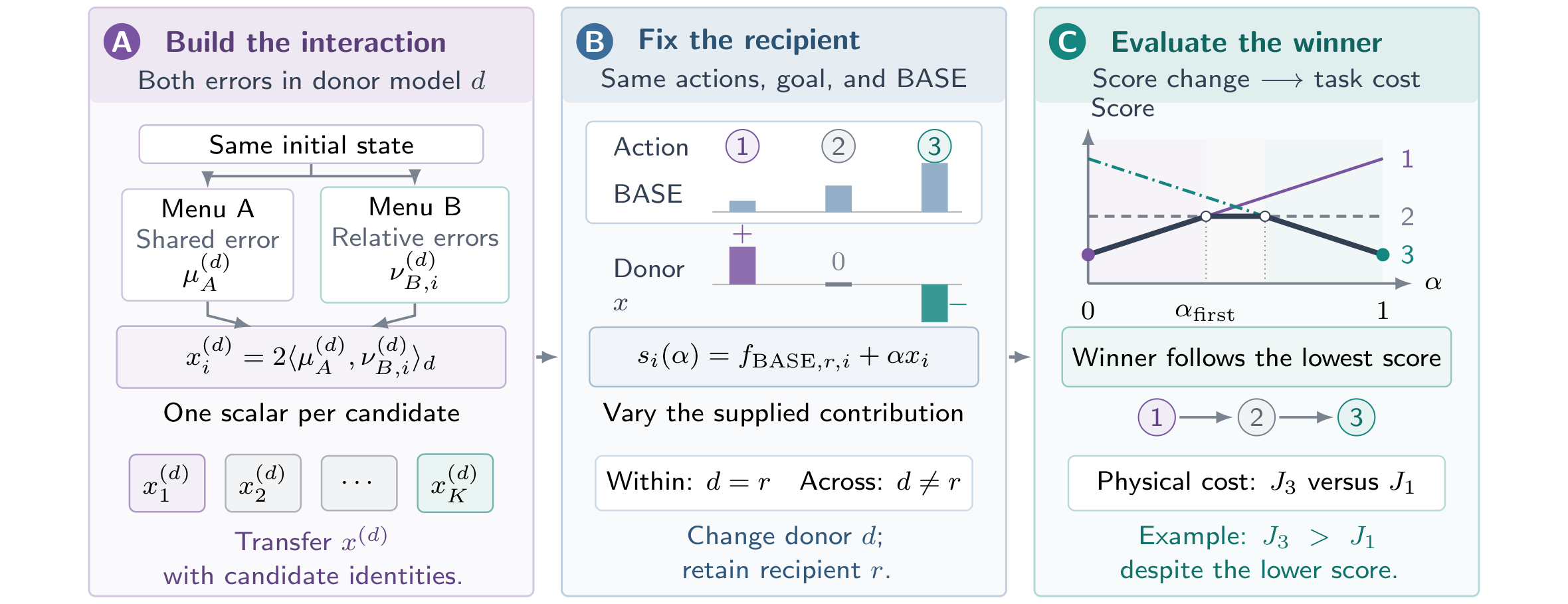}
\caption{Changing the score, selecting an action, and measuring its outcome. A: donor model \(d\) constructs a scalar interaction vector. B: the recipient actions, goal, and BASE remain fixed. C: the lowest score determines the winner; physical cost evaluates the choice. Candidate colors are shared across B--C, which illustrate three candidates. Donor norm or interaction RMS matching follows each study.}\label{fig:1}
\end{figure}

\subsection{Problem Description}

A visual world-model planner selects actions by comparing predicted endpoints with a goal. Its decision therefore depends not only on prediction accuracy but also on how the scoring metric ranks candidates by physical consequence. This section formalizes the candidate menu, the score function, and the score interaction that the interventions target.

Let \(s\) be a saved simulator state and \(\mathcal{A}_{s} = \{ a_{si}\}_{i = 1}^{K}\) its candidate action sequences. A frozen encoder \(f_{m}\) and predictor \(M_{m}\) produce

\stepcounter{equation}\begin{equation}
P_{si} = M_{m}^{H}\left( f_{m}\left( o_{s} \right),a_{si} \right),\qquad E_{si} = f_{m}\left( o_{s,H,i}^{exec} \right),\qquad G_{s} = f_{m}\left( o_{s}^{g} \right).\tag{1}\label{eq:1}
\end{equation}

where \(P_{si}\) is the predicted endpoint, \(E_{si}\) is the executed observation encoded by the same encoder, and \(G_{s}\) is the encoded goal. Additional native observation and action histories are implicit in the notation. Each candidate is executed after restoring the same saved state. Its terminal observation supplies \(E_{si}\), while the simulator independently supplies a task cost \(J_{si}\). Task costs are used to evaluate decisions after scoring. Outcome replacement changes only the scorer input from P to E; the physical actions, goal, model checkpoint, encoder, and scoring function remain fixed. The P/E comparison therefore changes prediction error while retaining the same encoded goal metric.

JEPA-WM (JEPA-WMs contributors, 2026) and DINO-WM use their released visual/pro\-prio\-cep\-tive metric,

\stepcounter{equation}\begin{equation}
c_{m}(z,G) = MSE\left( z_{v},G_{v} \right) + 0.1MSE\left( z_{p},G_{p} \right) = \left. \parallel z - G \right.\parallel_{m}^{2}.\tag{2}\label{eq:2}
\end{equation}

LeWM uses squared Euclidean distance in its projected 192-dimensional representation. The native comparisons retain the released readouts. In fixed-menu studies, candidates within \(10^{- 12}\) of the minimum score share selection mass uniformly. For source \(S\), let these weights be \(\pi_{si}^{S}\). Selected cost and raw regret are

\stepcounter{equation}\begin{equation}
C_{s}(S) = \sum_{i}^{}\pi_{si}^{S}J_{si},\qquad R_{s}(S) = C_{s}(S) - J_{s\text{*}},\qquad J_{s\text{*}} = \min_{i}J_{si}.\tag{3}\label{eq:3}
\end{equation}

Within a fixed menu, the sampled-oracle term cancels from regret differences, so they equal selected-cost differences. Across generated pools, reporting both sampled-oracle regret and absolute selected cost distinguishes ranking quality from candidate quality.

\subsection{Score Interaction}

For the quadratic score, let \(b_{i} = P_{i} - E_{i}\). Prediction changes a candidate score by

\stepcounter{equation}\begin{equation}
\delta_{i} = c_{m}\left( P_{i},G \right) - c_{m}\left( E_{i},G \right) = 2\langle E_{i} - G,b_{i}\rangle_{m} + \left. \parallel b_{i} \right.\parallel_{m}^{2}.\tag{4}\label{eq:4}
\end{equation}

The predicted gap between candidates \(i\) and \(j\) equals the executed-encoding gap plus \(\delta_{i} - \delta_{j}\). Selection therefore depends on error direction and candidate margins as well as error magnitude. Here \({\langle \cdot ,\  \cdot \rangle}_{m}\) and \({\| \cdot \|}_{m}\) denote the metric-induced inner product and its induced norm.

The mean error \(\mu\) is the average shift from executed to predicted endpoints in feature space; \(\nu_{i}\) records each candidate's deviation from that shift. For a complete menu of \(K_{0} = 16\) candidates.

\stepcounter{equation}\begin{equation}
b_{i} = P_{i} - E_{i},\qquad\mu = \frac{1}{K_{0}}\sum_{i}^{}b_{i},\qquad\nu_{i} = b_{i} - \mu.\tag{5}\label{eq:5}
\end{equation}

Writing \(f_{E,i} = c_{m}\left( E_{i},G \right)\) and \(f_{P,i} = c_{m}\left( P_{i},G \right)\), define

\stepcounter{equation}\begin{equation}
f_{add,i} = c_{m}\left( E_{i} + \mu,G \right) + c_{m}\left( E_{i} + \nu_{i},G \right) - c_{m}\left( E_{i},G \right).\tag{6}\label{eq:6}
\end{equation}

Expansion of the native squared-distance metric gives

\stepcounter{equation}\begin{equation}
f_{P,i} = f_{add,i} + x_{i},\qquad x_{i} = 2\langle\mu,\nu_{i}\rangle_{m},\qquad\sum_{i}^{}x_{i} = 0.\tag{7}\label{eq:7}
\end{equation}

The interaction depends on direction: a candidate-relative error opposed to the shared error has \(x_{i} < 0\) and receives a lower score, while an aligned error receives a higher score. These shifts change the winner when they overcome the gap in the remaining score. If the newly favored action has lower task cost J, the interaction improves the decision. This is how prediction-induced score changes can compensate for a mismatch between encoded goal distance and physical cost; the interventions below test whether that compensation occurs.

\textbf{Proposition 1 (Exact Score-Interaction Identity and Background Sensitivity).} \emph{Under the quadratic metric c\textsubscript{m}(z, G) = \ensuremath{\Vert}z \ensuremath{-} G\ensuremath{\Vert}\textsubscript{m}}\textsuperscript{2}\emph{, Equations (5)--(7) hold identically with \ensuremath{\Sigma}\textsubscript{i} x\textsubscript{i} = 0. Moreover, let i}\textsuperscript{*} \emph{\ensuremath{\in} arg min\textsubscript{i} f}\textsubscript{BASE,i} \emph{and j}\textsuperscript{*} \emph{\ensuremath{\in} arg min\textsubscript{j} (f}\textsubscript{BASE,j} \emph{+ x\textsubscript{j}). Then: (i) any winner switch j}\textsuperscript{*} \emph{\ensuremath{\neq} i}\textsuperscript{*} \emph{satisfies 0 \ensuremath{\leq} f}\textsubscript{BASE,j*} \emph{\ensuremath{-} f}\textsubscript{BASE,i*} \emph{\ensuremath{\leq} x\textsubscript{i*} \ensuremath{-} x\textsubscript{j*}; and (ii) replacing the receiving score f}\textsubscript{BASE} \emph{with f\textsubscript{E} shifts the switching threshold by the background-difference gap, so the same interaction vector x can yield opposite signed cost changes across receiving backgrounds.}

\emph{\textbf{Proof.}} Expanding \ensuremath{\Vert}(E\emph{\textsubscript{i}} \ensuremath{-} G) + \ensuremath{\mu} + \ensuremath{\nu}\emph{\textsubscript{i}}\ensuremath{\Vert}\emph{\textsubscript{m}}\textsuperscript{2} and subtracting \ensuremath{\Vert}(E\emph{\textsubscript{i}} \ensuremath{-} G) + \ensuremath{\mu}\ensuremath{\Vert}\emph{\textsubscript{m}}\textsuperscript{2} + \ensuremath{\Vert}(E\emph{\textsubscript{i}} \ensuremath{-} G) + \ensuremath{\nu}\emph{\textsubscript{i}}\ensuremath{\Vert}\emph{\textsubscript{m}}\textsuperscript{2} \ensuremath{-} \ensuremath{\Vert}E\emph{\textsubscript{i}} \ensuremath{-} G\ensuremath{\Vert}\emph{\textsubscript{m}}\textsuperscript{2} cancels all terms involving E\emph{\textsubscript{i}} \ensuremath{-} G and leaves 2\ensuremath{\langle}\ensuremath{\mu}, \ensuremath{\nu}\emph{\textsubscript{i}}\ensuremath{\rangle}\emph{\textsubscript{m}} = x\emph{\textsubscript{i}}; since \ensuremath{\Sigma}\emph{\textsubscript{i}} \ensuremath{\nu}\emph{\textsubscript{i}} = 0 by definition of \ensuremath{\mu}, \ensuremath{\Sigma}\emph{\textsubscript{i}} x\emph{\textsubscript{i}} = 0. For (i), optimality of j\textsuperscript{*} under f\textsubscript{BASE} + x gives f\textsubscript{BASE,j*} + x\emph{\textsubscript{j*}} \ensuremath{\leq} f\textsubscript{BASE,i*} + x\emph{\textsubscript{i*}}, while optimality of i\textsuperscript{*} under f\textsubscript{BASE} gives f\textsubscript{BASE,i*} \ensuremath{\leq} f\textsubscript{BASE,j*}. Part (ii) follows because replacing f\textsubscript{BASE} with f\emph{\textsubscript{E}} alters the candidate margin to f\emph{\textsubscript{E,j}} \ensuremath{-} f\emph{\textsubscript{E,i}}, which differs from f\textsubscript{BASE,j} \ensuremath{-} f\textsubscript{BASE,i} by the additive error terms in Equation (6). \ensuremath{\blacksquare}

\subsection{Architecture}

The overall architecture of the fixed-recipient framework comprises three modules.

Score Decomposition Module. This module separates the prediction error into a menu-shared mean \ensuremath{\mu} and candidate-relative deviations \(\nu_{i}\), and derives the scalar interaction \(x_{i} = 2{\langle\mu,\nu_{i}\rangle}_{m}\). The interaction is candidate-bound, has zero menu sum, and is computed without using physical cost \(J_{i}\).

Fixed-Recipient Intervention Module. This module modifies x in controlled ways while keeping recipient actions, goal, outcomes, and the remaining score fixed. It contains five interventions:

Deletion removes the native interaction while retaining the additive background \(f_{add}\).

Reassignment shifts the original interaction values across candidate identities in a fixed cyclic order, preserving their values, mean, and RMS while changing which action receives each value.

Background substitution adds the same native x to the executed-endpoint score \(f_{E}\), changing the receiving score.

Transport supplies an interaction constructed from another menu or model at the same state, while the recipient menu and background stay fixed.

Residual direction decomposes the transported interaction into a component inside the donor's score span and a residual component orthogonal to it, then deletes or randomizes the residual while matching energy.

Diagnostic Protocol Module. This module reports whether a score contribution changes the selected action, whether it changes physical cost, and whether it predicts harmful winner changes. It separates candidate binding, receiving-score background, and interaction direction as distinct determinants of decision value.

For recipient menu q and a separately sampled donor menu r at the same state, the donor supplies the shared error and the recipient supplies the candidate-relative errors:

\stepcounter{equation}\begin{equation}
\begin{matrix}
x_{i}^{r \rightarrow q} = 2\langle\mu_{r},\nu_{qi}\rangle_{m}, \\
f_{BASE,qi} = f_{P,qi} - x_{i}^{q \rightarrow q}, \\
f_{MATCH,qi} = f_{BASE,qi} + x_{i}^{r \rightarrow q}.
\end{matrix}\tag{8}\label{eq:8}
\end{equation}

All donor comparisons keep the recipient actions, outcomes, goal, and BASE score fixed. In the original Push transport study, a prescribed donor \(d\) from a different state provides the control. Here, \emph{x\textsubscript{i}\textsuperscript{q\ensuremath{\to}q}} denotes the native interaction when donor and recipient coincide (r = q).

\stepcounter{equation}\begin{equation}
\begin{matrix}
{\widetilde{\mu}}_{d} = \frac{\parallel \mu_{r} \parallel_{m}}{\parallel \mu_{d} \parallel_{m}}\mu_{d}, \\
f_{WRONG,qi} = f_{BASE,qi} + 2\langle{\widetilde{\mu}}_{d},\nu_{qi}\rangle_{m}.
\end{matrix}\tag{9}\label{eq:9}
\end{equation}

This matches the shared-error norm. Later task and model comparisons instead match the induced scalar interaction's RMS to the recipient's native interaction, as specified in Section 5. Equivalently, \emph{f}\textsubscript{WRONG,qi} = \emph{f}\textsubscript{BASE,qi} + \emph{x\textsubscript{i}\textsuperscript{d\ensuremath{\to}q}} with \emph{\ensuremath{\mu}\textsubscript{d}} rescaled to \ensuremath{\Vert}\emph{\ensuremath{\mu}\textsubscript{r}}\ensuremath{\Vert}\emph{\textsubscript{m}}. Since lower task cost indicates better performance, we report:

\stepcounter{equation}\begin{equation}
\begin{matrix}
B = C_{E} - C_{P},\ \ N = C_{BASE} - C_{E}, \\
U = C_{BASE} - C_{MATCH},\ \ V = C_{WRONG} - C_{MATCH}.
\end{matrix}\tag{10}\label{eq:10}
\end{equation}

Positive \(B\) favors predicted endpoints; positive \(N\) measures the deleted score's disadvantage to E; positive \(U\) and \(V\) favor same-state transport. Table 2 summarizes the notation.

\begin{table}[tbp]
\centering
\small
\setlength{\tabcolsep}{3.5pt}
\renewcommand{\arraystretch}{1.13}
\begin{tabular}{@{}>{\raggedright\arraybackslash}p{0.19000\dimexpr\linewidth-2\tabcolsep\relax}>{\raggedright\arraybackslash}p{0.81000\dimexpr\linewidth-2\tabcolsep\relax}@{}}
\toprule
\textbf{Symbol} & \textbf{Meaning} \\
\midrule
\(s\), \(\mathcal{A}_{s}\), \(K\) & Saved simulator state, its candidate menu, and the number of candidates; \(K_{0} = 16\) is the full menu. \\
\(f_{m}\), \(M_{m}\), \(c_{m}\) & Frozen encoder, predictor, and native score of model profile \(m\); \(c_{m}\) is the released metric of Equation 2. \\
\(P_{si}\), \(E_{si}\), \(G_{s}\), \(J_{si}\) & Predicted endpoint, encoded executed endpoint, encoded goal, and executed task cost of candidate \(i\) at state \(s\). Task cost evaluates the selected action. \\
\(R_{s}(S)\), \({\widetilde{R}}_{s}(S)\) & Raw and materiality-normalized regret of selector \(S\); \({\overline{R}}_{S}(K)\) averages raw regret over uniform submenus of size \(K\). \\
\(b_{i}\), \(\mu\), \(\nu_{i}\) & Prediction error \(b_{i} = P_{i} - E_{i}\), its menu mean \(\mu\), and the candidate-relative part \(\nu_{i} = b_{i} - \mu\). \\
\(x_{i}\) & Scalar score interaction \(x_{i} = 2\langle\mu,\nu_{i}\rangle_{m}\) with \(\sum_{i}^{}x_{i} = 0\); it redistributes scores among candidates without changing their sum. \\
BASE & Native score with its interaction removed: \(f_{P} - x^{native}\). \\
MATCH & The same background with a same-state donor interaction. \\
WRONG & The same background with the matched wrong-state control. \\
\(B\), \(N\) & \(B = C_{E} - C_{P}\): P advantage over E. \(N = C_{BASE} - C_{E}\): deletion disadvantage to E. (N = \(N_{16}\) at full menu \(K_{0}\) = 16; see Appendix B.) \(D_{del}\) = \(C_{BASE}\) \ensuremath{-} \(C_{P}\) (= B + \(N_{16}\) at \(K_{0}\) = 16; Table 6). \\
\(U\), \(V\) & \(U = C_{BASE} - C_{MATCH}\) and \(V = C_{WRONG} - C_{MATCH}\): positive values favor MATCH. \\
\bottomrule
\end{tabular}
\caption{Core notation for the fixed-recipient interventions. Study-specific contrasts are defined with their experiments.}\label{tab:2}
\end{table}

\subsection{Study Samples and Inference}

The main confirmatory studies use distinct physical-state cohorts. An initial endpoint-replacement benchmark evaluates JEPA-WM and DINO-WM on PushT and Wall, LeWorldModel on PushT, and a separate two-model MetaWorld Push sample (Zhou et al., 2025; Terver et al., 2026; Maes et al., 2026; Yu et al., 2020). In this initial benchmark, each task contributes 256 states shared by its models (distinct from the larger follow-up cohorts in Table 3). This comparison motivates the score interventions in Sections 4--6. The broader prediction and direct-selection diagnostics are defined and reported in Appendices A and A.2.

Each main follow-up tests a development-specified question on a new state sample; Table 3 keeps these samples distinct. Within each study, models and score variants are compared on the same initial states. The four harm-prediction profiles share one evaluation cohort, which is also used for the post-hoc feature comparisons. The initial Reach score-space controls reuse the 1,792-state donor-exchange cohort; a separate 2,048-state cohort tests the resulting residual-direction hypothesis under a frozen protocol. Repeated runs check reproducibility without increasing the independent sample count. Bootstrap inference resamples states, or complete four-state groups when donors link their outcomes. The benchmark uses 99\% intervals for the five-profile family and 97.5\% for the separate Push family; follow-up studies use their specified 95\% tests. Appendix E and the study-specific appendices give the resampling, qualification, and tie rules.

The score interventions use executed endpoint encodings to reconstruct E, \ensuremath{\mu}, and x; simulator costs evaluate the resulting choices. Harm-prediction models are fit on development data and frozen before evaluation on new states. Later feature comparisons are identified as post-hoc analyses. Planning-time experiments use the information available before candidate execution.

\begin{table}[tbp]
\centering
\small
\setlength{\tabcolsep}{3.5pt}
\renewcommand{\arraystretch}{1.13}
\begin{tabular}{@{}>{\raggedright\arraybackslash}p{0.23000\dimexpr\linewidth-4\tabcolsep\relax}>{\raggedright\arraybackslash}p{0.32000\dimexpr\linewidth-4\tabcolsep\relax}>{\raggedright\arraybackslash}p{0.45000\dimexpr\linewidth-4\tabcolsep\relax}@{}}
\toprule
\textbf{Question} & \textbf{State samples} & \textbf{Main comparison} \\
\midrule
Candidate binding & Push: 1,280 fresh states & Delete and reassign the interaction. \\
Transport and donor value & Push: 1,280 further fresh states; Pick Place: 2,624; Reach: 1,600 & Same-state versus wrong-state donors; task-specific outcomes. \\
Cross-model donors & Reach: 1,792 & Donor exchange; post-hoc score controls reuse this cohort. \\
Residual confirmation & Reach: 2,048 new states & Prespecified residual deletion and equal-energy randomization. \\
Harmful replacements & Push: 512 development; 3,264 fresh evaluation & Frozen predictors on changed selections. \\
\bottomrule
\end{tabular}
\caption{The three result modules and their state samples.}\label{tab:3}
\end{table}

The counts in Table 3 refer to physical initial states; cross-state donor comparisons resample complete four-state groups. The full study map is in Appendix A.

\section{Modeling Details of FR-Score}

\subsection{Score Decomposition}

For a fixed candidate menu, prediction error separates into a menu-shared mean \ensuremath{\mu} and candidate-relative deviations \(\nu_{i}\), as introduced in Equation (7). Expanding the quadratic goal-distance score gives the scalar interaction \emph{x\textsubscript{i} = 2\ensuremath{\langle}\ensuremath{\mu}, \ensuremath{\nu}\textsubscript{i}}\ensuremath{\rangle}\emph{\textsubscript{m}}.

By Proposition 1, this candidate-bound interaction has zero menu sum and is computed without using physical cost \emph{J\textsubscript{i}}, redistributing representation-space scores without changing their total. Within each receiving background, the interventions modify x while holding the remaining score, the recipient actions, the goal, and the physical outcomes fixed. The background-substitution control changes the receiving score from BASE to E.

\subsection{Fixed-Recipient Interventions}

The framework modifies x while keeping recipient actions, goal, outcomes, and the remaining score fixed. Five interventions are used.

\textbf{Deletion:} removes the native interaction while retaining BASE. It answers whether the contribution matters at all in its native receiving score.

\textbf{Reassignment:} shifts the original interaction values across candidate identities in a fixed cyclic order, preserving their values, mean, and RMS while changing which action receives each value. It answers whether candidate binding, not magnitude, carries the contribution's value.

\textbf{Background control:} adds the same native x to \(f_{E}\). It answers whether the interaction has a background-independent sign.

\textbf{Transport:} supplies an interaction constructed from another menu or model, as defined in Equation (8). A wrong-state donor matched in shared-error norm provides the control in Equation (9). This tests whether the interaction's value survives a change in the source of the shared error.

\textbf{Residual-direction tests:} decompose the transported interaction and delete or randomize its orthogonal component while matching energy. This tests whether direction carries value beyond magnitude.

Since lower task cost indicates better performance, the contrasts B, N, U, V follow Equation (10). Positive B favors predicted endpoints; positive N measures the deleted score's disadvantage to E; positive U and V favor same-state transport. All donor comparisons keep the recipient actions, outcomes, goal, and BASE score fixed.

\subsection{Transport and Residual Direction}

Same-state transport evaluates whether an interaction estimated from one independently sampled menu retains value when applied to another menu in the same simulator state. The recipient actions, outcomes, goal, and BASE score remain fixed. A wrong-state donor matched in shared-error norm provides the control in Equation (9). Later task and model comparisons instead match the induced scalar interaction's RMS to the recipient's native interaction.

The remaining unscaled-transport discrepancy between a transported interaction and the native one has the direct form

\stepcounter{equation}\begin{equation}
f_{\mathrm{MATCH},qi}-f_{P,qi}=2\langle\Delta\mu,\nu_{qi}\rangle_m,\qquad\Delta\mu=\mu_r-\mu_q.\tag{11}\label{eq:11}
\end{equation}

Under RMS-matched transport, \(\Delta\mu\  = \ \alpha_{q}\mu_{r}\  - \ \mu_{q}\), where \(\alpha_{q}\) is the matching scale. A donor discrepancy can be small along one recipient residual and large along another. Shared-error norm matching therefore leaves meaningful differences in the candidate-score vector.

Let \(\overline{x}\) denote the menu mean of \emph{x}, \textbf{1} the all-ones vector, and \emph{S\textsubscript{d}} the two-dimensional subspace spanned by the donor's centered \emph{P} and \emph{E} score vectors evaluated on the recipient menu. Residual-direction tests decompose the RMS-matched transported interaction as

\stepcounter{equation}\begin{equation}
x = \overline{x}\mathbf{1} + x_{\parallel} + x_{\bot},\qquad x_{\parallel} \in \mathcal{S}_{d},\quad x_{\bot}\bot\mathcal{S}_{d},\tag{12}\label{eq:12}
\end{equation}

Residual deletion removes \emph{x}\textsubscript{\ensuremath{\perp}} while retaining the original amplitude of \(x_{\parallel}\). Equal-energy randomization replaces \emph{x}\textsubscript{\ensuremath{\perp}} with a direction of the same RMS in the zero-mean orthogonal complement; the projected component and total centered interaction energy remain fixed. These controls test whether direction carries decision value beyond magnitude.

\textbf{Proposition 2 (Transport Discrepancy, Residual Sensitivity, and Submenu Amplification).} \emph{(i) Under same-state transport (Equations (8) and (11)), the candidate-score discrepancy satisfies |f}\textsubscript{MATCH,qi} \emph{\ensuremath{-} f\textsubscript{P,qi}| \ensuremath{\leq} 2\ensuremath{\Vert}\ensuremath{\Delta}\ensuremath{\mu}\ensuremath{\Vert}\textsubscript{m} \ensuremath{\Vert}\ensuremath{\nu}\textsubscript{qi}\ensuremath{\Vert}\textsubscript{m}, so MATCH preserves the native P winner i* whenever the native P margin exceeds 2 max\textsubscript{i \ensuremath{\neq} i*} |\ensuremath{\langle}\ensuremath{\Delta}\ensuremath{\mu}, \ensuremath{\nu}\textsubscript{qi} \ensuremath{-} \ensuremath{\nu}\textsubscript{q,i*}\ensuremath{\rangle}\textsubscript{m}|. (ii) In the orthogonal decomposition (12), matching centered interaction energy RMS(x) leaves the pairwise difference x\textsubscript{i} \ensuremath{-} x\textsubscript{j} sensitive to equal-RMS replacements of x}\textsubscript{\ensuremath{\perp}} \emph{by up to 2\ensuremath{\surd}2\ensuremath{\Vert}x}\textsubscript{\ensuremath{\perp}}\emph{\ensuremath{\Vert}}\textsubscript{2}\emph{. (iii) On any tie-free menu of m candidates, uniform K-submenu averaging concentrates selection weight w\textsubscript{m,K}(r) monotonically onto rank r = 1 as K grows from 2 to m. This score-rank statement does not imply monotonic physical-cost differences.}

\emph{\textbf{Proof.}} Part (i) follows from Equation (11) by the Cauchy--Schwarz inequality on \ensuremath{\langle}\ensuremath{\Delta}\ensuremath{\mu}, \ensuremath{\nu}\emph{\textsubscript{qi}}\ensuremath{\rangle}\emph{\textsubscript{m}}; moreover, if f\emph{\textsubscript{P,qi}} \ensuremath{-} f\emph{\textsubscript{P,q,i*}} > 2|\ensuremath{\langle}\ensuremath{\Delta}\ensuremath{\mu}, \ensuremath{\nu}\emph{\textsubscript{qi}} \ensuremath{-} \ensuremath{\nu}\emph{\textsubscript{q,i*}}\ensuremath{\rangle}\emph{\textsubscript{m}}| for all i \ensuremath{\neq} i*, then f\textsubscript{MATCH,qi} \ensuremath{-} f\textsubscript{MATCH,q,i*} > 0, preserving winner i*. For (ii), since x\textsubscript{\ensuremath{\perp}} is orthogonal to 1 and to S\emph{\textsubscript{d}}, replacing x\textsubscript{\ensuremath{\perp}} by any equal-RMS vector x\ensuremath{\prime}\textsubscript{\ensuremath{\perp}} preserves \ensuremath{\Vert}x\textsubscript{\ensuremath{\parallel}} + x\textsubscript{\ensuremath{\perp}}\ensuremath{\Vert}\textsuperscript{2} while changing x\emph{\textsubscript{i}} \ensuremath{-} x\emph{\textsubscript{j}} by (x\ensuremath{\prime}\textsubscript{\ensuremath{\perp},i} \ensuremath{-} x\textsubscript{\ensuremath{\perp},i}) \ensuremath{-} (x\ensuremath{\prime}\textsubscript{\ensuremath{\perp},j} \ensuremath{-} x\textsubscript{\ensuremath{\perp},j}), which can flip the sign in Proposition 1(i). The magnitude of this gap change is at most \(\sqrt{2}\|{x\prime}_{\bot}\  - \ x_{\bot}\| _{2}\  \leq \ 2\sqrt{2}\| x_{\bot}\| _{2}\). Part (iii) follows from Equation (D.2): w\emph{\textsubscript{m,K}}(1) = K/m increases strictly with K, reaching w\emph{\textsubscript{m,m}}(1) = 1 and w\emph{\textsubscript{m,m}}(r) = 0 for r > 1. \ensuremath{\blacksquare}

\subsection{Harm Prediction}

Two logistic predictors are fitted on development states and frozen before evaluation. The three-feature baseline uses the candidate margin, interaction RMS, and their log ratio. The seven-feature predictor adds the first winner-switch location, intermediate-switch count, final score gain, and normalized interaction advantage of the final winner. The target is whether MATCH selects a higher-cost action than BASE, conditional on an eligible change of winner with finite score features and a non-tied physical cost difference. Both predictors use offline score features reconstructed from executed endpoint encodings; neither uses held-out physical costs as inputs.

Held-out physical costs determine the harm labels. For label Y and predicted harm probability p, let \ensuremath{\ell}(Y, p) denote binary log loss. Within each nonempty four-state donor group g, the paired reduction from the margin/RMS baseline to the augmented predictor is

\stepcounter{equation}\begin{equation}
\Delta_{g} = {mean}_{s \in g,\, eligible}\left\lbrack \ell\left( Y_{s},p_{margin,s} \right)-\ell\left( Y_{s},p_{aug,s} \right) \right\rbrack\tag{13}\label{eq:13}
\end{equation}

The primary estimand weights nonempty donor-group means equally, with group-bootstrap inference preserving dependence from shared donors. The prespecified test requires a positive one-sided 95\% lower bound in each model-context profile.

\section{Experiments}

\subsection{Experimental Setup}

We evaluate frozen JEPA-WM and DINO-WM planners on MetaWorld Push, Pick Place, and Reach without retraining any world-model checkpoint. On Push, the primary candidate-binding analysis uses 1,280 states and the cross-menu transport experiment uses 1,280 additional states, while harm prediction uses 512 development states and 3,264 fresh evaluation states. On Pick Place, interaction fidelity is tested on 2,624 states. On Reach, the native-interaction extension uses 1,600 states and cross-model donor exchange uses a separate 1,792-state cohort, and a prespecified test on 2,048 new states isolates the JEPA residual direction. Across these experiments, physical-cost contrasts are in millimeters; interaction fidelity is a dimensionless log ratio, and harm prediction uses log loss and AUC. Intervals follow each study's specified statistical family; the primary residual-direction test uses adjusted one-sided 98.75\% lower bounds against a prespecified 0.5 mm threshold. Note that JEPA-WM and DINO-WM share pretrained DINOv2 backbone weights, so cross-model donor exchanges compare predictors and native metrics built on a common visual encoder rather than fully independent architectures.

\subsection{Candidate Binding and Score Background}

Replacing P with E removes endpoint prediction error without changing the scoring metric or candidate actions. Yet the resulting decisions improve for PushT-JEPA and deteriorate for both models in MetaWorld Push; four other comparisons remain unresolved (Figure 2).

\begin{figure}[tbp]
\centering\includegraphics[width=\linewidth]{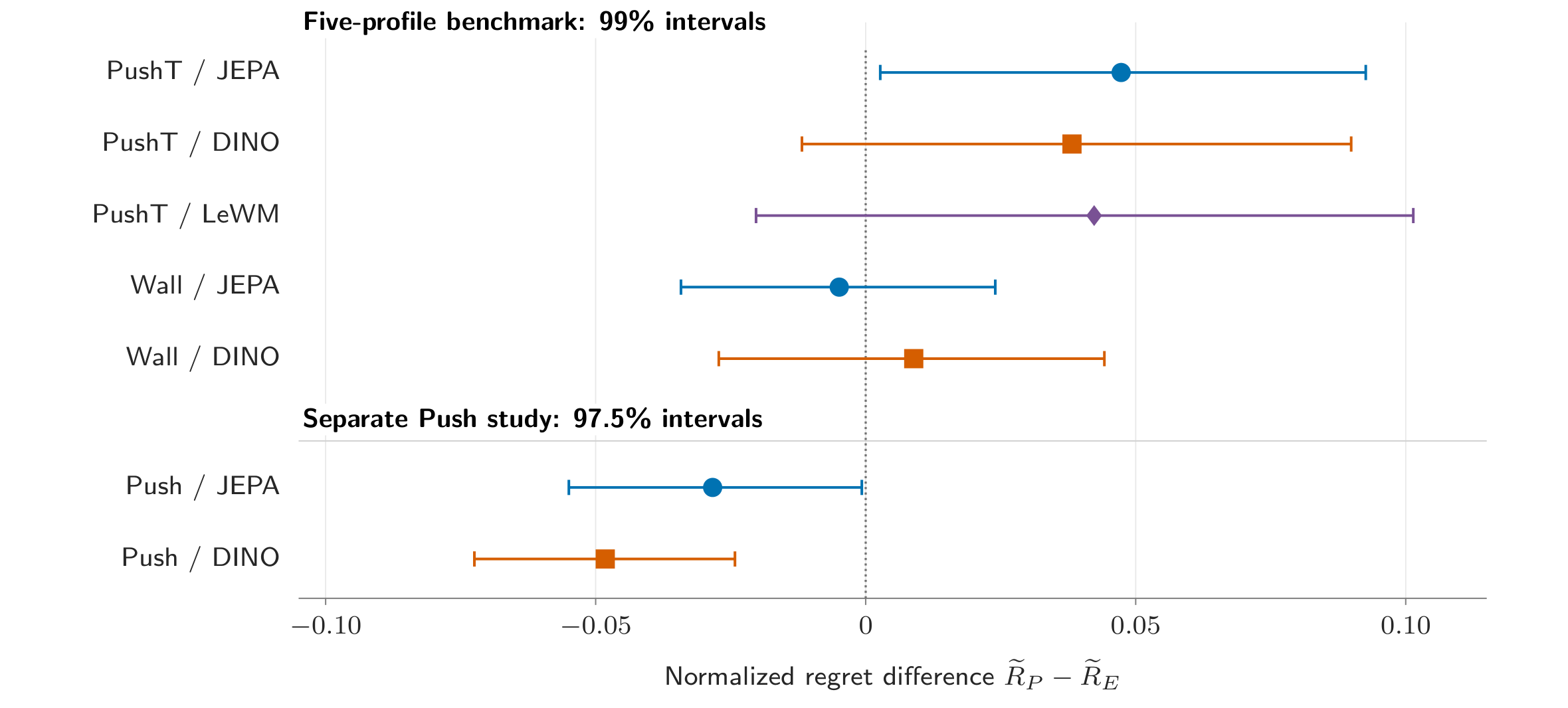}
\caption{Endpoint replacement has different effects across interfaces. Points show paired mean differences in normalized regret; bars show two-sided Bonferroni-adjusted intervals, with the level indicated for each study. Positive values favor executed endpoints (E); negative values favor predicted endpoints (P). The four unresolved comparisons whose intervals span zero are PushT/DINO, PushT/LeWM, Wall/JEPA, and Wall/DINO.}\label{fig:2}
\end{figure}

Table 4 reports deletion, reassignment, and score-background effects on 1,280 Push states. P selects lower-cost actions than E by 1.372 mm for JEPA and 1.060 mm for DINO. Removing x reverses that ordering: BASE exceeds E by 3.912 and 4.042 mm, respectively. The paired deletion penalties relative to P are 5.284 and 5.101 mm. Cyclic reassignment raises cost by 6.517 and 6.453 mm despite preserving the interaction's values and RMS. The background comparison reverses the effect: adding the correctly bound x to E raises cost by 1.252 and 1.163 mm. A candidate-bound error interaction therefore has no background-independent label such as "beneficial error."

\begin{table}[tbp]
\centering
\small
\setlength{\tabcolsep}{3.5pt}
\renewcommand{\arraystretch}{1.13}
\begin{tabular}{@{}>{\raggedright\arraybackslash}p{0.46000\dimexpr\linewidth-4\tabcolsep\relax}>{\raggedright\arraybackslash}p{0.27000\dimexpr\linewidth-4\tabcolsep\relax}>{\raggedright\arraybackslash}p{0.27000\dimexpr\linewidth-4\tabcolsep\relax}@{}}
\toprule
\textbf{Contrast} & \textbf{JEPA-WM} & \textbf{DINO-WM} \\
\midrule
P advantage over E, \(B\) & 1.372 [1.044, 1.695] & 1.060 [0.769, 1.354] \\
Deleted score minus E, \(N_{16}\) & 3.912 [3.541, 4.285] & 4.042 [3.648, 4.433] \\
Reassigned score minus P, \(Q_{16}\) & 6.517 [6.188, 6.846] & 6.453 [6.139, 6.768] \\
Score-background contrast, \(C_{E + x} - C_{E}\) & 1.252 [0.899, 1.611] & 1.163 [0.830, 1.506] \\
\bottomrule
\end{tabular}
\caption{Candidate binding on 1,280 Push states}\label{tab:4}
\end{table}

Values are raw paired mean selected-cost differences in mm (without subtracting materiality \ensuremath{\delta}) with two-sided 95\% bootstrap intervals (2.5\%--97.5\% quantiles; matching the right-hand interval column in Table B.1, whereas Table B.1 also reports one-sided 95\% lower bounds). Positive B favors P; positive N\textsubscript{16} and Q\textsubscript{16} quantify the costs of deletion and reassignment at K = 16. Appendices B and D.1 report the submenu trends, including H\emph{\textsubscript{x}} = N\textsubscript{16} \ensuremath{-} N\textsubscript{2} measuring how the deletion penalty scales with candidate count.

\subsection{Cross-Menu Transport}

Same-state transport retains substantial, but incomplete, decision value. MATCH lowers selected cost relative to BASE and the norm-matched wrong-state control in both models. Its mean gain over BASE is 3.080 mm for JEPA and 3.785 mm for DINO, recovering 60.7\% and 74.5\% of the respective BASE-to-P selected-cost gaps (which equal the raw regret gaps on fixed menus). All eight one-sided bounds for B, N, U, and V are positive under the prespecified intersection-union test. MATCH nevertheless selects actions with mean costs 1.993 and 1.294 mm higher than native P. The transfer therefore recovers part of the native interaction's benefit without reproducing its full ranking. On Pick Place (2,624 states), same-state transport similarly achieves positive interaction-fidelity log ratios and lower selected costs than BASE and WRONG (Appendix C.2, Table C.2).

\begin{figure}[tbp]
\centering\includegraphics[width=\linewidth]{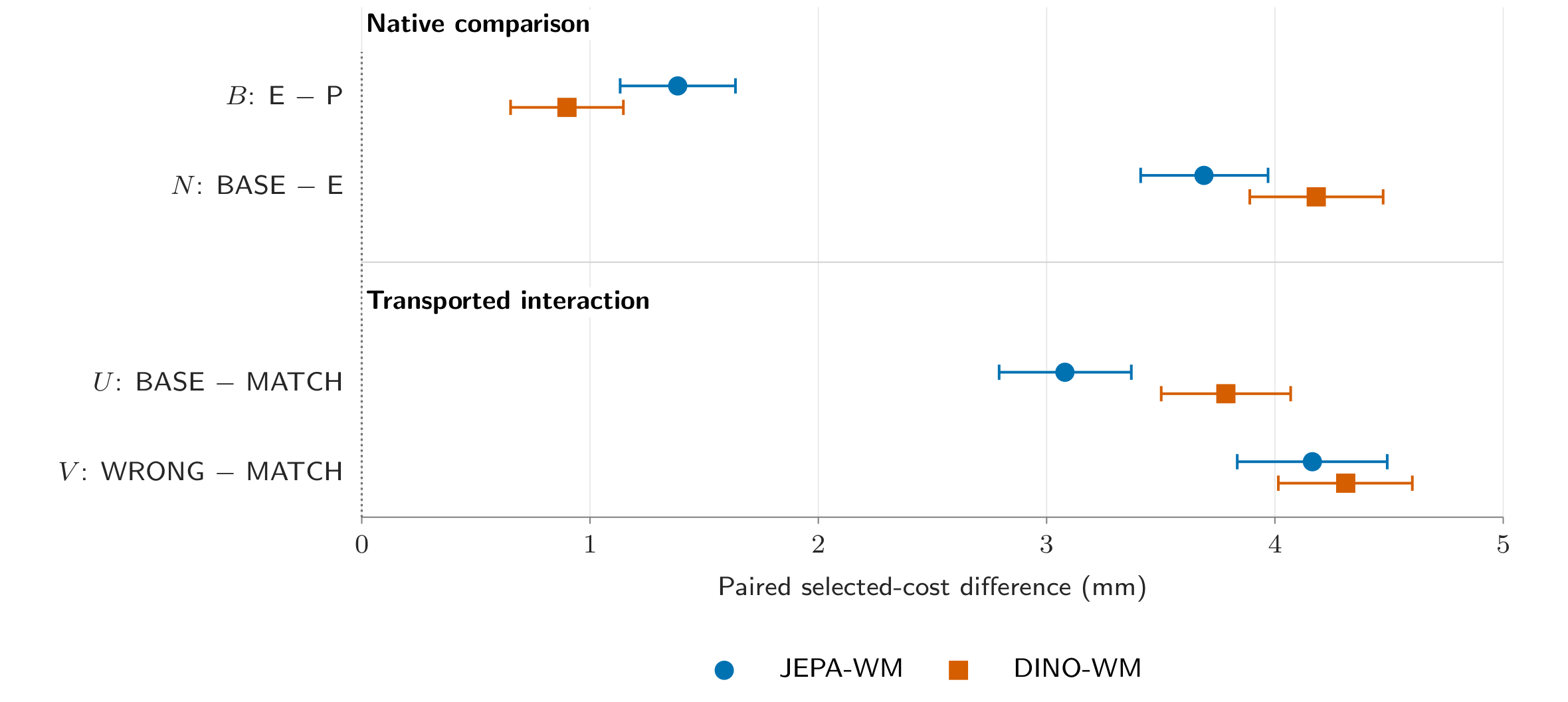}
\caption{Same-state transport retains value across independent Push menus. The upper rows compare native P and interaction-deleted BASE with E. Positive \emph{U} and \emph{V} favor MATCH over BASE and the norm-matched wrong-state control.}\label{fig:3}
\end{figure}

\begin{table}[tbp]
\centering
\small
\setlength{\tabcolsep}{3.5pt}
\renewcommand{\arraystretch}{1.13}
\begin{tabular}{@{}>{\raggedright\arraybackslash}p{0.12000\dimexpr\linewidth-8\tabcolsep\relax}>{\raggedright\arraybackslash}p{0.14000\dimexpr\linewidth-8\tabcolsep\relax}>{\raggedright\arraybackslash}p{0.13000\dimexpr\linewidth-8\tabcolsep\relax}>{\raggedright\arraybackslash}p{0.23000\dimexpr\linewidth-8\tabcolsep\relax}>{\raggedright\arraybackslash}p{0.38000\dimexpr\linewidth-8\tabcolsep\relax}@{}}
\toprule
\textbf{Model} & \textbf{Contrast} & \textbf{Mean} & \textbf{95\% lower bound} & \textbf{95\% interval} \\
\midrule
JEPA & \(B\) & 1.384 & 1.172 & [1.132, 1.637] \\
JEPA & \(N\) & 3.689 & 3.456 & [3.412, 3.970] \\
JEPA & \(U\) & 3.080 & 2.839 & [2.792, 3.371] \\
JEPA & \(V\) & 4.164 & 3.888 & [3.835, 4.492] \\
DINO & \(B\) & 0.899 & 0.691 & [0.652, 1.146] \\
DINO & \(N\) & 4.181 & 3.937 & [3.890, 4.474] \\
DINO & \(U\) & 3.785 & 3.547 & [3.502, 4.069] \\
DINO & \(V\) & 4.310 & 4.063 & [4.015, 4.602] \\
\bottomrule
\end{tabular}
\caption{Independent-menu transport on 1,280 further Push states}\label{tab:5}
\end{table}

Values are selected-cost differences in mm; uncertainty resamples complete four-state donor groups. All eight one-sided lower bounds are positive, satisfying the prespecified intersection-union joint test (each contrast tested at one-sided \ensuremath{\alpha} = 0.05 without further Bonferroni division).

\subsection{Donor Identity and Residual Direction}

On 1,600 Reach states, the prespecified joint native-interaction criterion is not met because DINO fails to show positive lower bounds (Table 6). Given this failed joint criterion, we report the cross-model donor-exchange contrasts on a separate 1,792-state cohort (Table C.3, Figure 4) as secondary/exploratory comparisons: a JEPA-derived interaction selects lower-cost actions than a DINO-derived interaction on both fixed BASE recipients, by 1.602 and 1.130 mm. On the DINO recipient, its own donor more closely reconstructs the native interaction yet yields higher cost. Fidelity to the native score pattern and physical decision value are therefore not interchangeable. Follow-up fusion, projection, and initial residual controls reusing this 1,792-state cohort (Tables C.4--C.6) are post-hoc analyses, whereas the 2,048-state test below (Table 7) is a prespecified confirmation.

\begin{figure}[tbp]
\centering\includegraphics[width=\linewidth]{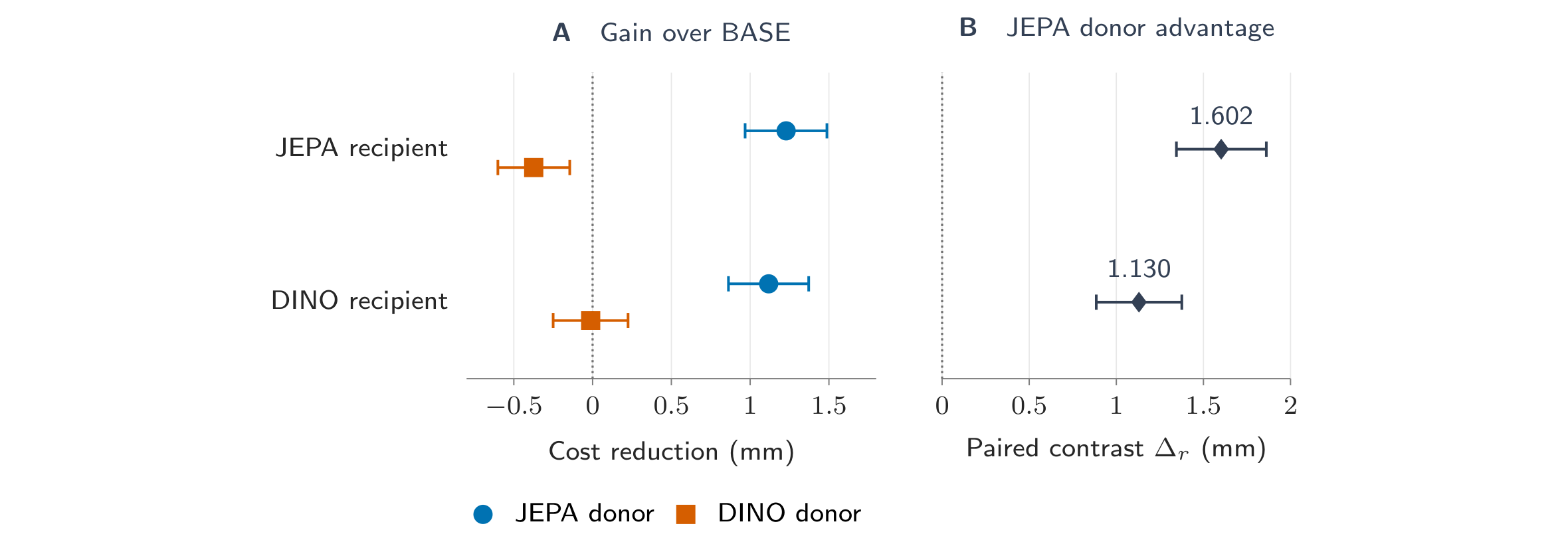}
\caption{JEPA supplies the more useful interaction on both Reach recipients. A: mean gain over each fixed recipient's BASE after exact RMS matching. B: directly paired donor contrasts on the same states. Bars show secondary two-sided 95\% group-bootstrap intervals.}\label{fig:4}
\end{figure}

\begin{table}[tbp]
\centering
\small
\setlength{\tabcolsep}{3.5pt}
\renewcommand{\arraystretch}{1.13}
\begin{tabular}{@{}>{\raggedright\arraybackslash}p{0.12000\dimexpr\linewidth-8\tabcolsep\relax}>{\raggedright\arraybackslash}p{0.14000\dimexpr\linewidth-8\tabcolsep\relax}>{\raggedright\arraybackslash}p{0.13000\dimexpr\linewidth-8\tabcolsep\relax}>{\raggedright\arraybackslash}p{0.23000\dimexpr\linewidth-8\tabcolsep\relax}>{\raggedright\arraybackslash}p{0.38000\dimexpr\linewidth-8\tabcolsep\relax}@{}}
\toprule
\textbf{Model} & \textbf{Contrast} & \textbf{Mean} & \textbf{95\% lower bound} & \textbf{95\% interval} \\
\midrule
JEPA & \(D_{del}\) & 1.467 & 1.216 & [1.168, 1.767] \\
JEPA & \(U\) & 1.622 & 1.381 & [1.335, 1.910] \\
JEPA & \(V\) & 1.036 & 0.780 & [0.730, 1.343] \\
DINO & \(D_{del}\) & 0.140 & \ensuremath{-}0.107 & [\ensuremath{-}0.156, 0.433] \\
DINO & \(U\) & 0.139 & \ensuremath{-}0.093 & [\ensuremath{-}0.137, 0.415] \\
DINO & \(V\) & \ensuremath{-}0.158 & \ensuremath{-}0.387 & [\ensuremath{-}0.430, 0.116] \\
\bottomrule
\end{tabular}
\caption{Reach independent-menu extension on 1,600 fresh states (distinct from the 1,792-state donor-exchange cohort in Table C.3). D\textsubscript{del} denotes the native-interaction deletion contrast (C\textsubscript{BASE} \ensuremath{-} C\emph{\textsubscript{P}}); U and V follow Table 2. Table 6 and Table C.3 use different cohorts and estimands; U and the donor contrast are not interchangeable.}\label{tab:6}
\end{table}

The prespecified 2,048-state test isolates the JEPA residual direction. Removing it raises cost by 1.559/1.449 mm on JEPA/DINO recipients; equal-energy randomization raises cost by 1.950/2.000 mm. All four adjusted lower bounds exceed 0.5 mm (Table 7). Preserving energy is thus insufficient to preserve this direction's contribution.

\begin{table}[tbp]
\centering
\small
\setlength{\tabcolsep}{3.5pt}
\renewcommand{\arraystretch}{1.13}
\begin{tabular}{@{}>{\raggedright\arraybackslash}p{0.16000\dimexpr\linewidth-6\tabcolsep\relax}>{\raggedright\arraybackslash}p{0.25000\dimexpr\linewidth-6\tabcolsep\relax}>{\raggedright\arraybackslash}p{0.29000\dimexpr\linewidth-6\tabcolsep\relax}>{\raggedright\arraybackslash}p{0.30000\dimexpr\linewidth-6\tabcolsep\relax}@{}}
\toprule
\textbf{Recipient} & \textbf{Control} & \textbf{Mean cost increase (mm)} & \textbf{Adjusted one-sided lower bound (mm)} \\
\midrule
JEPA & Delete residual & 1.559 & 1.274 \\
JEPA & Random residual & 1.950 & 1.699 \\
DINO & Delete residual & 1.449 & 1.184 \\
DINO & Random residual & 2.000 & 1.759 \\
\bottomrule
\end{tabular}
\caption{Residual-direction effects confirmed on 2,048 new Reach states.}\label{tab:7}
\end{table}

The donor is JEPA in all four primary comparisons. Positive control-minus-full cost favors the complete interaction. Inference resamples 512 four-state groups.

\subsection{Harm Prediction}

The seven-feature predictor improves held-out log loss over the margin/RMS baseline in all four profiles, with augmented AUC ranging from 0.5977 to 0.6738 (compared to 0.4717--0.5045 for the three-feature baseline AUC in Table 8). A supplementary post-hoc comparison against a constant predictor (Table F.1) supports improvement (lower log loss is better) for JEPA (0.5802 vs. 0.6236 on A0; 0.5957 vs. 0.6329 on A1) but remains unresolved or slightly worse on DINO (0.5845 vs. 0.5928 on A0; 0.6204 vs. 0.6178 on A1), while the three-feature baseline performs worse than the constant predictor across all four profiles.

\begin{figure}[tbp]
\centering\includegraphics[width=\linewidth]{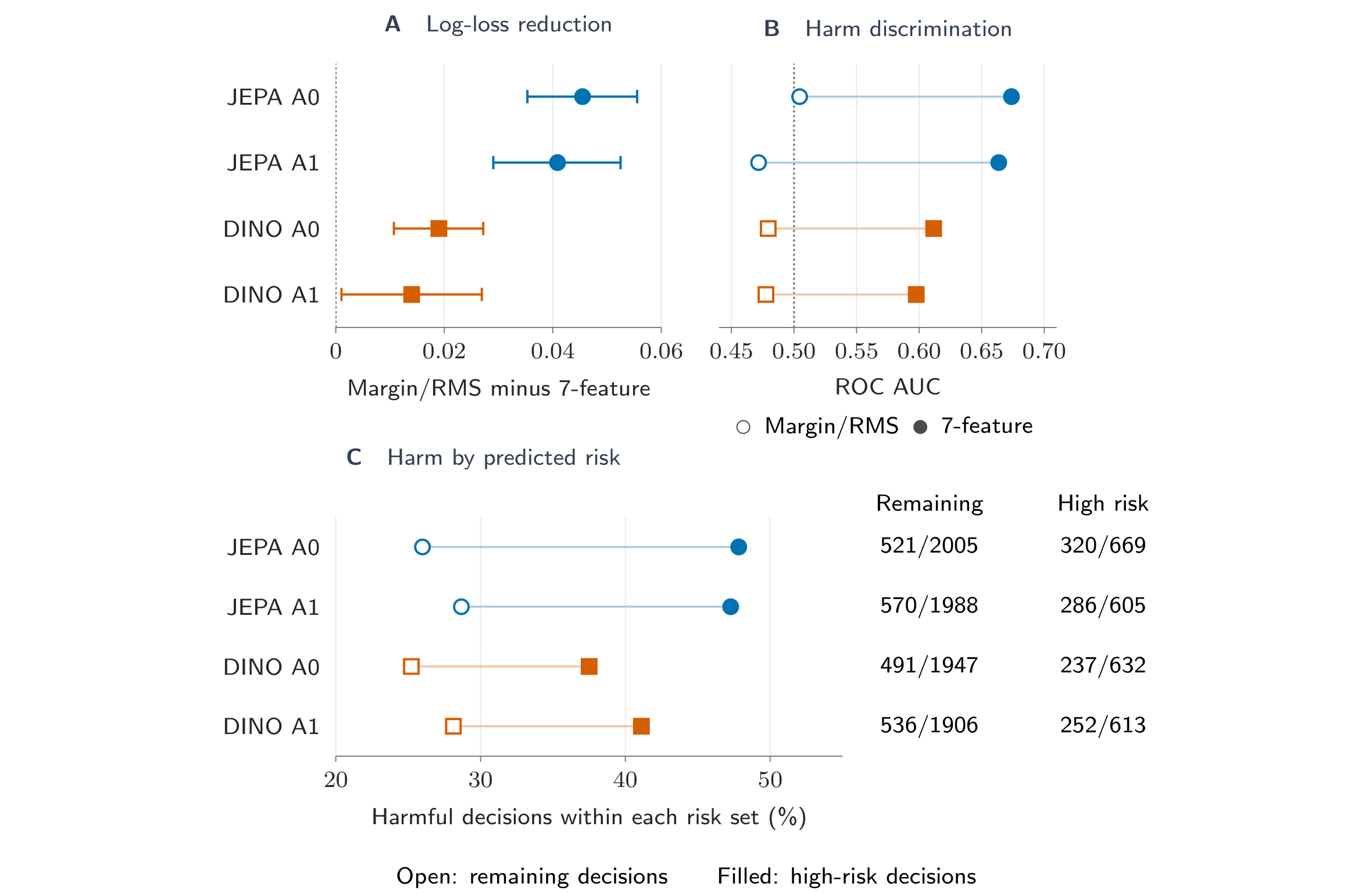}
\caption{Score summaries help predict harmful winner changes. A: paired log-loss reduction. B: AUC point estimates. C: observed harm fractions. Risk thresholds were frozen on development data.}\label{fig:5}
\end{figure}

\begin{table}[tbp]
\centering
\footnotesize
\setlength{\tabcolsep}{3.5pt}
\renewcommand{\arraystretch}{1.13}
\begin{tabular}{@{}>{\raggedright\arraybackslash}p{0.10500\dimexpr\linewidth-10\tabcolsep\relax}>{\raggedright\arraybackslash}p{0.10000\dimexpr\linewidth-10\tabcolsep\relax}>{\raggedright\arraybackslash}p{0.30000\dimexpr\linewidth-10\tabcolsep\relax}>{\raggedright\arraybackslash}p{0.16500\dimexpr\linewidth-10\tabcolsep\relax}>{\raggedright\arraybackslash}p{0.16500\dimexpr\linewidth-10\tabcolsep\relax}>{\raggedright\arraybackslash}p{0.16500\dimexpr\linewidth-10\tabcolsep\relax}@{}}
\toprule
\textbf{Model} & \textbf{Context} & \textbf{Log-loss gain [one-sided 95\% lower bound]} & \textbf{Augmented AUC} & \textbf{Baseline AUC} & \textbf{Coverage (\%)} \\
\midrule
JEPA & A0 & 0.04549 [0.03695] & 0.6738 & 0.5045 & 25.02 \\
JEPA & A1 & 0.04088 [0.03094] & 0.6637 & 0.4717 & 23.33 \\
DINO & A0 & 0.01901 [0.01203] & 0.6116 & 0.4794 & 24.51 \\
DINO & A1 & 0.01399 [0.00316] & 0.5977 & 0.4776 & 24.34 \\
\bottomrule
\end{tabular}
\caption{Harm-prediction evaluation on 3,264 Push states.}\label{tab:8}
\end{table}

Positive group-mean log-loss improvement favors the augmented predictor. All four primary one-sided lower bounds exceed zero. Coverage is the fraction of eligible changed decisions assigned to the augmented predictor's high-risk set. Augmented AUC refers to the seven-feature predictor (0.5977--0.6738 reported in the text), whereas Baseline AUC refers to the three-feature margin/RMS baseline.

At the development-fixed thresholds, high-risk groups cover 23.33--25.02\% of eligible changed decisions, with harm fractions of 37.5--47.8\% versus 25.2--28.7\% outside. Nevertheless, mean signed cost changes remain negative in all four high-risk groups: beneficial replacements still offset harmful ones on average. Harm discrimination and net decision value require different evaluations.

\begin{figure}[tbp]
\centering\includegraphics[width=\linewidth]{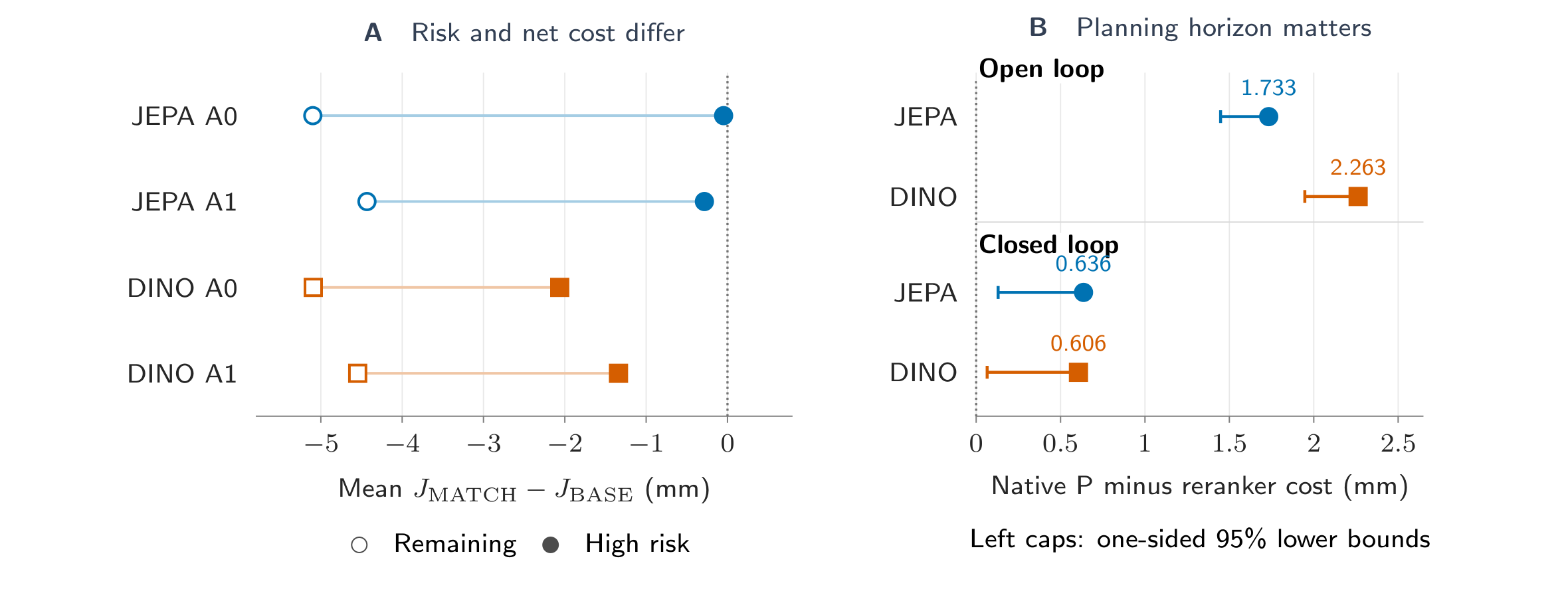}
\caption{Risk discrimination and control value require different measurements. A: mean signed cost changes within frozen risk strata; all high-risk means remain negative because beneficial replacements offset harmful ones. B: the independently trained planning-time reranker. Points are mean gains and left caps are one-sided 95\% lower bounds.}\label{fig:6}
\end{figure}

\subsection{Planning-Time Selection}

A separately trained planning-time reranker provides a complementary test. On its fresh open-loop cohort of 896 states, it reduces terminal cost relative to native P by 1.733 mm for JEPA and 2.263 mm for DINO; both gains exceed the prespecified 0.5 mm threshold. On a fresh closed-loop cohort of 896 initial states, with up to six replans and 150 low-level controls, gains are 0.636 and 0.606 mm under repeated replanning. Both closed-loop one-sided directional tests are positive, but neither point gain reaches the prespecified 1 mm practical threshold. The smaller closed-loop means across these independently sampled, disjoint 896-state cohorts preclude a paired comparison and do not, by themselves, identify a causal effect of replanning; they show why a one-step result is insufficient evidence of practical closed-loop improvement.

\begin{figure}[tbp]
\centering\includegraphics[width=\linewidth]{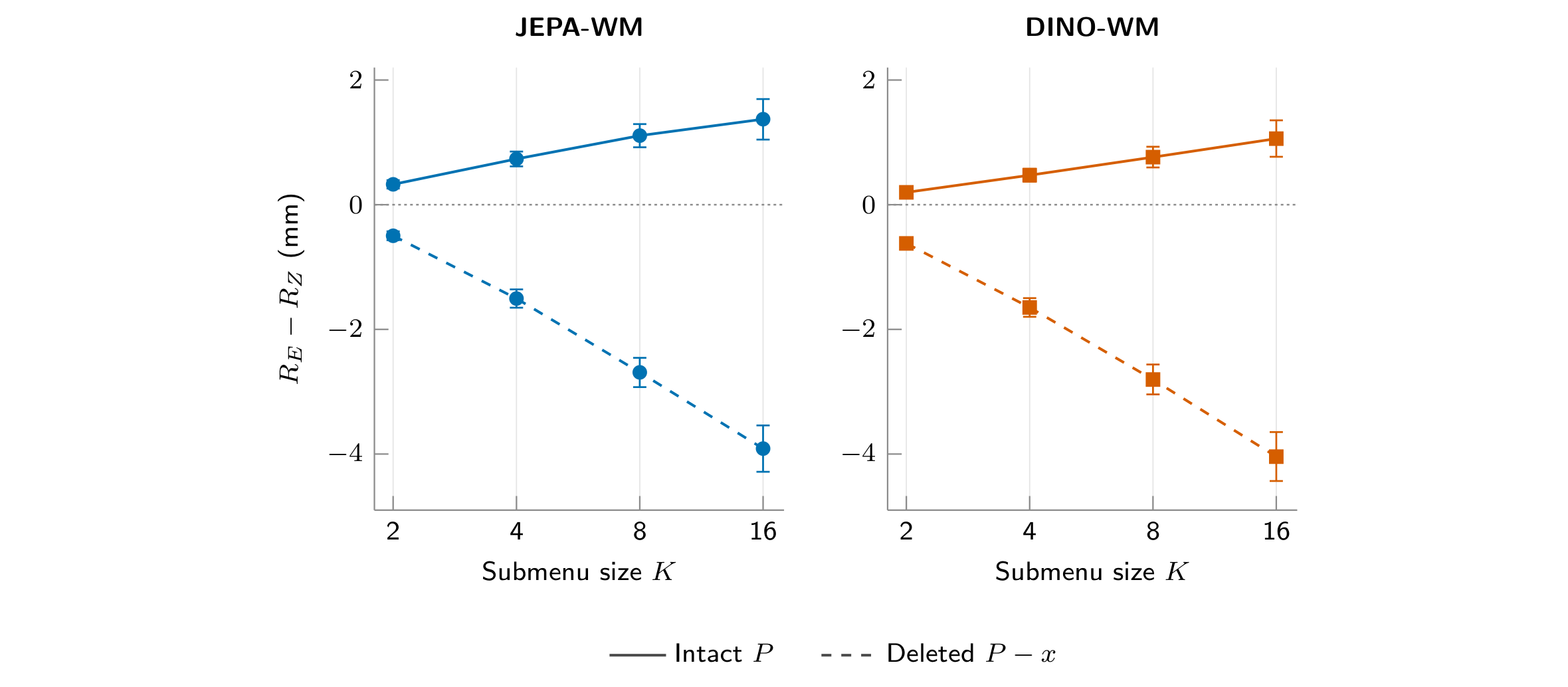}
\caption{Deleting the interaction reverses the mean P/E ordering and its K2-to-K16 trend. Positive values favor the displayed selector over E. Panels share the same axes; error bars are pointwise two-sided 95\% intervals. Full-menu scores and x remain fixed across submenus.}\label{fig:7}
\end{figure}

\begin{figure}[tbp]
\centering\includegraphics[width=\linewidth]{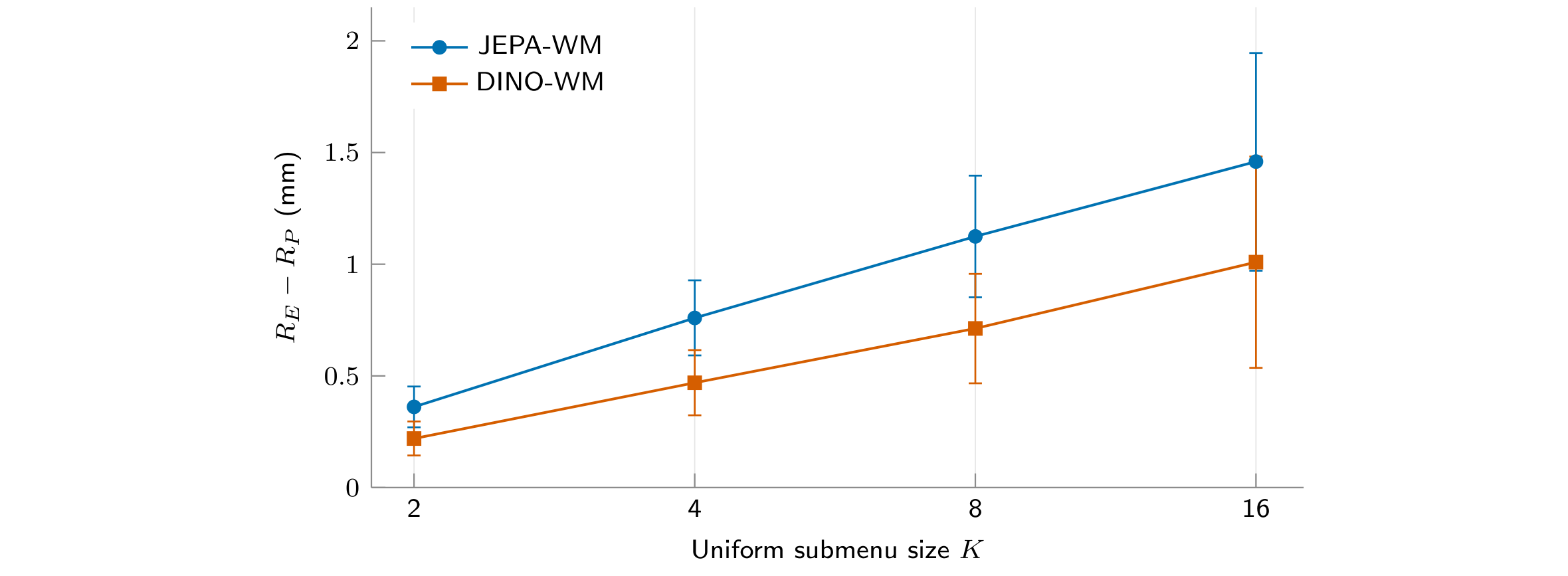}
\caption{The mean P advantage increases with candidate count on the fixed menus. Points use the prespecified equal-generator average; bars are descriptive two-sided 95\% intervals from the fresh confirmation. Both sources' absolute selected costs improve, while individual-state trends vary.}\label{fig:8}
\end{figure}

\section{Conclusion}

This study has introduced FR-Score, a fixed-recipient score intervention framework for examining how prediction-induced scalar score contributions affect physical action selection. The framework applies to any planner that ranks a finite candidate set by a quadratic representation-space score, and we demonstrated it on frozen JEPA-WM and DINO-WM checkpoints in MetaWorld Push, Pick Place, and Reach. In Push, the shared--relative interaction's decision value depends on candidate assignment and receiving score background, with same-state transport retaining value under final amplitude matching. In Reach, fixed-recipient comparisons favor the JEPA donor over the DINO donor, while separate confirmation establishes the contribution of a specific JEPA residual direction beyond matched energy. Frozen score summaries also help predict harmful winner changes, although improvement over a constant predictor is model dependent and risk discrimination does not establish a useful rejection policy.

The diagnostic separates fidelity to a score contribution, the action ranking it produces, and the physical cost of the selected action. The comparisons identify functional effects conditional on frozen checkpoints and sampled candidate menus; they do not explain how the relevant structures arose in training. An important next question is whether controlled training can preserve or shape such decision-relevant contributions. A complementary challenge is to estimate useful score corrections from information available at planning time and validate their value under repeated control.

The findings concern fixed released checkpoints, simulated tasks, and the tested local candidate distributions; JEPA-WM and DINO-WM share DINOv2 backbone weights, and the prespecified joint native-interaction criterion is not met in Reach.

\FloatBarrier
\appendix

\FloatBarrier
\setcounter{table}{0}\renewcommand{\thetable}{A.\arabic{table}}
\section{Benchmark definitions, samples, and complete results}

The benchmark diagnostics below are referenced from Sections 3.4 and 5.1. The score-interaction definitions used in the follow-up studies appear in Equations (7)--(10) of the main text.

\subsection{Regret and diagnostic questions}

For the benchmark only, the frozen metric additionally accounts for task materiality \(\delta\). Let \(h_{s} = \max_{i}J_{si} - J_{s\text{*}} - \delta\) and \(\varepsilon = 10^{- 12}\). Define

\stepcounter{equation}\begin{equation}
\widetilde R_s(S)=\left(\sum_i\pi_{si}^{S}[J_{si}-J_{s*}-\delta]_+\right)/h_s\quad\text{for }h_s>\varepsilon,\quad\text{and }0\text{ for }h_s\leq\varepsilon.\tag{A.1}\label{eq:A.1}
\end{equation}

Raw regret never subtracts \(\delta\). Push and Reach distances, PushT coverage cost, and Wall distances retain their own units.

The benchmark separates predictive and decision quality into four measurements. \textbf{B1} asks whether supplying the candidate action improves endpoint prediction over a separately predicted zero-action reference \(P_{s0}\):

\stepcounter{equation}\begin{equation}
b_{1,s} = \frac{1}{K}\sum_{i}^{}\frac{\left. \parallel P_{s0} - E_{si} \right.\parallel_{m}^{2} - \left. \parallel P_{si} - E_{si} \right.\parallel_{m}^{2}}{\text{max\{}\left. \parallel P_{s0} - E_{si} \right.\parallel_{m}^{2},10^{- 12}\}}.\tag{A.2}\label{eq:A.2}
\end{equation}

The zero-action execution is not selectable. Positive B1 indicates that action conditioning improves endpoint prediction relative to the zero-action reference.

\textbf{B2} measures that remaining action-effect error. With \(u_{i} = P_{si} - P_{s0}\) and \(v_{i} = E_{si} - E_{s0}\), the candidate statistic is \(\left. \parallel u_{i} - v_{i} \right.\parallel_{m}/\left. \parallel v_{i} \right.\parallel_{m}\). Cosine, magnitude ratio, and all 120 unordered candidate-pair differences are retained separately. Ratios with negligible denominators are marked ineligible, not replaced by zero. These quantities describe a profile's native geometry, not comparable physical errors across architectures.

\textbf{B3} asks whether native P-based selection beats two specified development-fit comparators. Its lifts are \({\widetilde{R}}_{s}\left( C_{j} \right) - {\widetilde{R}}_{s}(P)\); both mean lower confidence bounds must be positive. The comparators provide fixed development-trained references for attributing native selection lift. \textbf{B4} replaces only P with E and measures

\stepcounter{equation}\begin{equation}
B_{4,s} = {\widetilde{R}}_{s}(P) - {\widetilde{R}}_{s}(E).\tag{A.3}\label{eq:A.3}
\end{equation}

Positive B4 favors executed-endpoint replacement. The later selection-breadth contrast \(D(K) = R_{E}(K) - R_{P}(K)\) is positive when P performs better.

\subsection{Complete benchmark results}

Tables A.1--A.3 report the four diagnostics under their separate statistical families. Action conditioning improves prediction across the evaluated profiles, while comparator lift and endpoint replacement depend on the interface.

\begin{table}[tbp]
\centering
\small
\setlength{\tabcolsep}{3.5pt}
\renewcommand{\arraystretch}{1.13}
\begin{tabular}{@{}>{\raggedright\arraybackslash}p{0.24000\dimexpr\linewidth-4\tabcolsep\relax}>{\raggedright\arraybackslash}p{0.30000\dimexpr\linewidth-4\tabcolsep\relax}>{\raggedright\arraybackslash}p{0.46000\dimexpr\linewidth-4\tabcolsep\relax}@{}}
\toprule
\textbf{Study} & \textbf{Evaluation sample} & \textbf{Comparison} \\
\midrule
Benchmark A & PushT 256; Wall 256 & Five profiles; B1--B4, 99\% family inference. \\
Benchmark B & Push 256 & Two profiles; B1--B4, 97.5\% family inference. \\
Selection breadth & Push 640 & P/E on fixed submenus; two generators. \\
Deletion and binding & Push 1,280 & Delete, transplant, and reassign the interaction. \\
Cross-menu transport & Push 1,280; 320 groups & Same-state and norm-matched wrong-state donors. \\
Harm prediction & Push 512 development; 3,264 evaluation; 816 groups & Frozen predictors; A0/A1 proposal contexts. \\
Task extension & Pick Place 2,624; 656 groups & Interaction fidelity primary; cost consequences secondary. \\
Native interaction & Reach 1,600; 400 groups & Deletion, same-state recovery, wrong-state control. \\
Cross-model donors & Reach 1,792; 448 groups & Donor exchange and reused-state score controls. \\
Residual confirmation & Reach 2,048; 512 groups & Frozen JEPA-donor deletion and randomization comparisons. \\
Signed-effect development & Push/Reach: 128 per task & Affine score and effect prediction. \\
Reranker development & Push 64 reused; 16 groups & Full head versus equal-coverage control. \\
Open-loop reranker & Push 896; 224 groups & Frozen planning-time selector; 0.5 mm threshold. \\
Closed-loop reranker & Push 896, disjoint & Up to six replans and 150 controls; 1 mm threshold. \\
Training and initialization & Separate Push 512 & Five fixed seed pairs per model; T/O histories. \\
One-chunk search & PushT 64 & Adaptive/frozen proposals at a fixed budget. \\
Closed-loop search & PushT 64, disjoint & Proposal updates within six replans. \\
Mechanism diagnostics & Push development, reused & Readout, history, and feature/score edits. \\
\bottomrule
\end{tabular}
\caption{Complete study inventory. Counts are physical states; donor dependence is handled by four-state groups. Models, candidate generators, transfer directions, and deterministic repeats are repeated measurements within the stated units.}\label{tab:A.1}
\end{table}

Counts are physical states; donor dependence is handled by four-state groups. Models, candidate generators, transfer directions, and deterministic repeats are repeated measurements within the stated units.

\begin{table}[tbp]
\centering
\small
\setlength{\tabcolsep}{3.5pt}
\renewcommand{\arraystretch}{1.13}
\begin{tabular}{@{}>{\raggedright\arraybackslash}p{0.12000\dimexpr\linewidth-6\tabcolsep\relax}>{\raggedright\arraybackslash}p{0.15000\dimexpr\linewidth-6\tabcolsep\relax}>{\raggedright\arraybackslash}p{0.35000\dimexpr\linewidth-6\tabcolsep\relax}>{\raggedright\arraybackslash}p{0.38000\dimexpr\linewidth-6\tabcolsep\relax}@{}}
\toprule
\textbf{Task} & \textbf{Model} & \textbf{B1 gain [lower]} & \textbf{B2 error [interval]} \\
\midrule
PushT & JEPA-WM & 0.7739 [0.7652] & 0.5426 [0.5298, 0.5564] \\
PushT & DINO-WM & 0.7856 [0.7767] & 0.5384 [0.5246, 0.5536] \\
PushT & LeWM & 0.8248 [0.8083] & 0.4186 [0.4036, 0.4344] \\
Wall & JEPA-WM & 0.9290 [0.9172] & 0.2841 [0.2739, 0.2944] \\
Wall & DINO-WM & 0.9115 [0.8973] & 0.3206 [0.3075, 0.3352] \\
\bottomrule
\end{tabular}
\caption{Prediction evidence in the reproduced five-profile family. B1 shows mean gain [one-sided 99\% lower bound]; B2 shows mean normalized candidate-effect error [two-sided 99\% interval]. Each task contributes 256 states. Native feature metrics differ across models.}\label{tab:A.2}
\end{table}

B1 shows mean gain [one-sided 99\% lower bound]; B2 shows mean normalized candidate-effect error [two-sided 99\% interval]. Each task contributes 256 states. Native feature metrics differ across models.

\begin{table}[tbp]
\centering
\small
\setlength{\tabcolsep}{3.5pt}
\renewcommand{\arraystretch}{1.13}
\begin{tabular}{@{}>{\raggedright\arraybackslash}p{0.18000\dimexpr\linewidth-6\tabcolsep\relax}>{\raggedright\arraybackslash}p{0.27000\dimexpr\linewidth-6\tabcolsep\relax}>{\raggedright\arraybackslash}p{0.27000\dimexpr\linewidth-6\tabcolsep\relax}>{\raggedright\arraybackslash}p{0.28000\dimexpr\linewidth-6\tabcolsep\relax}@{}}
\toprule
\textbf{Profile} & \textbf{B3:} \(C_{1}\) \textbf{lift [lower]} & \textbf{B3:} \(C_{2}\) \textbf{lift [lower]} & \textbf{B4: replacement benefit} \\
\midrule
PushT--JEPA & \ensuremath{-}0.0039 [\ensuremath{-}0.0644] & \ensuremath{-}0.0085 [\ensuremath{-}0.0761] & 0.0473 [0.0027, 0.0926] \\
PushT--DINO & 0.0301 [\ensuremath{-}0.0328] & 0.0255 [\ensuremath{-}0.0456] & 0.0382 [\ensuremath{-}0.0118, 0.0899] \\
PushT--LeWM & \ensuremath{-}0.0335 [\ensuremath{-}0.1075] & \ensuremath{-}0.0381 [\ensuremath{-}0.1134] & 0.0423 [\ensuremath{-}0.0203, 0.1014] \\
Wall--JEPA & 0.2030 [0.1511] & 0.2267 [0.1766] & \ensuremath{-}0.0049 [\ensuremath{-}0.0342, 0.0240] \\
Wall--DINO & 0.1751 [0.1209] & 0.1988 [0.1421] & 0.0089 [\ensuremath{-}0.0272, 0.0442] \\
\bottomrule
\end{tabular}
\caption{Decision evidence in the same five-profile family.}\label{tab:A.3}
\end{table}

B3 is comparator-minus-P normalized regret, with one-sided 99\% lower bounds; both comparator bounds must exceed zero. B4 is P-minus-E normalized regret, with two-sided 99\% intervals. Positive B4 favors replacement.

\begin{table}[tbp]
\centering
\small
\setlength{\tabcolsep}{3.5pt}
\renewcommand{\arraystretch}{1.13}
\begin{tabular}{@{}>{\raggedright\arraybackslash}p{0.16000\dimexpr\linewidth-8\tabcolsep\relax}>{\raggedright\arraybackslash}p{0.17000\dimexpr\linewidth-8\tabcolsep\relax}>{\raggedright\arraybackslash}p{0.17000\dimexpr\linewidth-8\tabcolsep\relax}>{\raggedright\arraybackslash}p{0.17000\dimexpr\linewidth-8\tabcolsep\relax}>{\raggedright\arraybackslash}p{0.33000\dimexpr\linewidth-8\tabcolsep\relax}@{}}
\toprule
\textbf{Model} & \textbf{Mean} & \textbf{Lower} & \textbf{Upper} & \textbf{Historical B4 direction} \\
\midrule
JEPA-WM & \ensuremath{-}0.028341 & \ensuremath{-}0.054963 & \ensuremath{-}0.000715 & Negative \\
DINO-WM & \ensuremath{-}0.048222 & \ensuremath{-}0.072456 & \ensuremath{-}0.024207 & Inconclusive \\
\bottomrule
\end{tabular}
\caption{Separate MetaWorld Push reproduction: B4 normalized-regret reduction, P minus E, on 256 states.}\label{tab:A.4}
\end{table}

Two-sided 97.5\% intervals apply to the separate Push family; negative values indicate increased regret after executed-endpoint replacement.

\FloatBarrier
\setcounter{table}{0}\renewcommand{\thetable}{B.\arabic{table}}
\section{Complete score-intervention results}

The contrasts below complement Table 4 of the main text; its first three rows (\(B\), \(N_{16}\), and \(Q_{16}\)) appear in Table B.1 alongside the submenu-amplification contrasts (\(A\) and \(H_{x}\)).

The deletion, reassignment, and submenu-amplification contrasts reported here give the paired empirical estimates corresponding to Proposition 1(i) and Proposition 2(iii) in the main text; the background-substitution contrast (\(C_{E + x} - C_{E}\), corresponding to Proposition 1(ii)) is reported in Table 4, while the transport and residual-direction tests corresponding to Proposition 2(i)--(ii) appear in Appendix C.

The full-menu interaction is computed once and retained for every uniform submenu of size \(K \in \{ 2,4,8,16\}\). Both candidate generators receive equal weight within each state.

Let \(R_{Z}(K)\) denote expected raw regret after exact uniform-submenu averaging and equal closed/open averaging within a state, followed by the population mean. Retain \(B = D_{P}(16)\) and \(A = D_{P}(16) - D_{P}(2)\) for \(D_{P}(K) = R_{E}(K) - R_{P}(K)\), and define

\stepcounter{equation}\begin{equation}
\begin{matrix}
N(K) = R_{P - x}(K) - R_{E}(K),\ \ N_{16} = N(16), \\
H_{x} = N(16) - N(2),\ \ Q_{16} = R_{cyclic}(16) - R_{P}(16).
\end{matrix}\tag{B.1}\label{eq:B.1}
\end{equation}

Family 0 requires positive one-sided 95\% lower bounds for B and A in both models. Conditional on that result, Family 1 requires the same for \(N_{16}\), \(H_{x}\), and \(Q_{16}\). The joint test requires positive bounds for all ten contrasts. One shared set of 50,000 state-level bootstrap draws preserves the paired models, generators, and submenus across all ten contrasts, using one-sided 95\% lower bounds (5\% quantile, distinct from the two-sided 95\% intervals in Table 4). The independent sample consists of 1,280 physical states.

\begin{table}[tbp]
\centering
\small
\setlength{\tabcolsep}{3.5pt}
\renewcommand{\arraystretch}{1.13}
\begin{tabular}{@{}>{\raggedright\arraybackslash}p{0.12000\dimexpr\linewidth-8\tabcolsep\relax}>{\raggedright\arraybackslash}p{0.14000\dimexpr\linewidth-8\tabcolsep\relax}>{\raggedright\arraybackslash}p{0.13000\dimexpr\linewidth-8\tabcolsep\relax}>{\raggedright\arraybackslash}p{0.23000\dimexpr\linewidth-8\tabcolsep\relax}>{\raggedright\arraybackslash}p{0.38000\dimexpr\linewidth-8\tabcolsep\relax}@{}}
\toprule
\textbf{Model} & \textbf{Contrast} & \textbf{Mean} & \textbf{95\% lower bound} & \textbf{95\% interval} \\
\midrule
JEPA & \(B\) & 1.372 & 1.099 & [1.044, 1.695] \\
JEPA & \(A\) & 1.045 & 0.790 & [0.741, 1.347] \\
JEPA & \(N_{16}\) & 3.912 & 3.601 & [3.541, 4.285] \\
JEPA & \(H_{x}\) & 3.414 & 3.130 & [3.075, 3.755] \\
JEPA & \(Q_{16}\) & 6.517 & 6.243 & [6.188, 6.846] \\
DINO & \(B\) & 1.060 & 0.816 & [0.769, 1.354] \\
DINO & \(A\) & 0.862 & 0.629 & [0.584, 1.141] \\
DINO & \(N_{16}\) & 4.042 & 3.712 & [3.648, 4.433] \\
DINO & \(H_{x}\) & 3.420 & 3.122 & [3.063, 3.776] \\
DINO & \(Q_{16}\) & 6.453 & 6.189 & [6.139, 6.768] \\
\bottomrule
\end{tabular}
\caption{Fresh score-interaction confirmation on 1,280 Push states. All values are mm; generators are averaged within state. Every one-sided lower bound is positive, satisfying all ten components of the prespecified joint test. Two-sided intervals display uncertainty for the same paired-state comparisons.}\label{tab:B.1}
\end{table}

Define the deletion-induced regret change relative to the intact predicted score as

\stepcounter{equation}\begin{equation}
X(K)\  = \ R_{P - x}(K)\  - \ R_{P}(K).\tag{B.2}\label{eq:B.2}
\end{equation}

The same decomposition gives

\stepcounter{equation}\begin{equation}
X(16)\  = \ B\  + \ N_{16},\ \ \ X(16)\  - \ X(2)\  = \ A\  + \ H_{x}.\tag{B.3}\label{eq:B.3}
\end{equation}

The candidate-count result is equally specific. The intact P advantage increases by 1.045/0.862 mm from K2 to K16, while the edited score's advantage over E is \ensuremath{-}N(K) and changes by \ensuremath{-}Hx, namely \ensuremath{-}3.414/\ensuremath{-}3.420 mm. Deleting x reverses the sign of the average amplification; Figure 7 of the main text traces both selectors in submenu size. The deletion effect itself grows by 4.459 [4.104, 4.814] mm for JEPA and 4.282 [3.920, 4.646] mm for DINO. Both contrasts are computed from the same paired data.

\FloatBarrier
\setcounter{table}{0}\renewcommand{\thetable}{C.\arabic{table}}
\section{Complete transport and task comparisons}

\subsection{Push Transport}

The transport contrasts reported here underlie the summary in Section 5.3 and use the definitions in Equations (8)--(10) of the main text. Both transfer directions are selected separately and averaged within each state, followed by equal weighting of the two candidate generators. A deterministic ordering assigns states to 320 four-state cycles and chooses wrong-state donors without self-donation. The primary procedure first tests positive B and N in both models, then positive U and V. All eight contrasts use the same 50,000 group-bootstrap draws. Zero-norm cases follow the fixed implementation rule.

\begin{table}[tbp]
\centering
\small
\setlength{\tabcolsep}{3.5pt}
\renewcommand{\arraystretch}{1.13}
\begin{tabular}{@{}>{\raggedright\arraybackslash}p{0.18000\dimexpr\linewidth-8\tabcolsep\relax}>{\raggedright\arraybackslash}p{0.20500\dimexpr\linewidth-8\tabcolsep\relax}>{\raggedright\arraybackslash}p{0.20500\dimexpr\linewidth-8\tabcolsep\relax}>{\raggedright\arraybackslash}p{0.20500\dimexpr\linewidth-8\tabcolsep\relax}>{\raggedright\arraybackslash}p{0.20500\dimexpr\linewidth-8\tabcolsep\relax}@{}}
\toprule
 & \multicolumn{2}{c}{\textbf{JEPA-WM}} & \multicolumn{2}{c}{\textbf{DINO-WM}} \\
\textbf{Arm} & \textbf{Selected cost} & \textbf{Regret} & \textbf{Selected cost} & \textbf{Regret} \\
\midrule
P & 128.525 & 3.736 & 128.654 & 3.865 \\
E & 129.908 & 5.119 & 129.553 & 4.764 \\
MATCH & 130.518 & 5.729 & 129.948 & 5.159 \\
BASE & 133.597 & 8.808 & 133.734 & 8.945 \\
WRONG & 134.682 & 9.893 & 134.258 & 9.469 \\
\bottomrule
\end{tabular}
\caption{Absolute means on the transport sample, in mm; lower is better. Every arm selects among the same recipient actions. Paired uncertainty appears in Table 5. MATCH improves BASE and WRONG while remaining above P and E in mean regret, defined relative to the shared sampled-menu oracle.}\label{tab:C.1}
\end{table}

\subsection{Pick Place Interaction Fidelity}

The fixed task order admits Pick Place after Button Press and Button Press Topdown show zero true-cost span on every A0/A1/B menu. The 2,624 evaluation states are disjoint from development and form 656 four-state donor groups. A0 uses independent Rademacher perturbations; A1 uses a shared shift with sign-paired orthogonal directions. Each source menu has perturbation RMS 0.1, and recipient B is independently diffuse. We calculate R within each state, average within donor groups, and bootstrap the group means. Specifically, \emph{R} = log(\ensuremath{\Vert}\emph{x}\textsubscript{native}\ensuremath{\Vert}\textsuperscript{2} / \ensuremath{\Vert}\emph{x}\textsubscript{MATCH} \ensuremath{-} \emph{x}\textsubscript{native}\ensuremath{\Vert}\textsuperscript{2}), which is computed within each state, averaged within four-state donor groups, and bootstrapped across groups.

\begin{table}[tbp]
\centering
\footnotesize
\setlength{\tabcolsep}{3.5pt}
\renewcommand{\arraystretch}{1.13}
\begin{tabular}{@{}>{\raggedright\arraybackslash}p{0.10000\dimexpr\linewidth-10\tabcolsep\relax}>{\raggedright\arraybackslash}p{0.10000\dimexpr\linewidth-10\tabcolsep\relax}>{\raggedright\arraybackslash}p{0.13000\dimexpr\linewidth-10\tabcolsep\relax}>{\raggedright\arraybackslash}p{0.14000\dimexpr\linewidth-10\tabcolsep\relax}>{\raggedright\arraybackslash}p{0.18000\dimexpr\linewidth-10\tabcolsep\relax}>{\raggedright\arraybackslash}p{0.35000\dimexpr\linewidth-10\tabcolsep\relax}@{}}
\toprule
\textbf{Model} & \textbf{Context} & \textbf{Contrast} & \textbf{Mean} & \textbf{Lower bound} & \textbf{Interval} \\
\midrule
JEPA & A0 & \(R\) & 2.067 & 2.027 & [2.020, 2.114] \\
JEPA & A0 & \(U\) & 3.703 & 3.494 & [3.452, 3.960] \\
JEPA & A0 & \(V\) & 3.601 & 3.383 & [3.342, 3.863] \\
JEPA & A1 & \(R\) & 1.459 & 1.421 & [1.414, 1.504] \\
JEPA & A1 & \(U\) & 2.783 & 2.571 & [2.530, 3.039] \\
JEPA & A1 & \(V\) & 2.753 & 2.531 & [2.489, 3.023] \\
DINO & A0 & \(R\) & 1.996 & 1.958 & [1.951, 2.042] \\
DINO & A0 & \(U\) & 3.110 & 2.916 & [2.878, 3.337] \\
DINO & A0 & \(V\) & 2.826 & 2.634 & [2.598, 3.055] \\
DINO & A1 & \(R\) & 1.389 & 1.350 & [1.343, 1.434] \\
DINO & A1 & \(U\) & 2.511 & 2.318 & [2.282, 2.739] \\
DINO & A1 & \(V\) & 2.179 & 1.985 & [1.947, 2.411] \\
\bottomrule
\end{tabular}
\caption{Pick Place results on 2,624 states in 656 donor groups.}\label{tab:C.2}
\end{table}

R is the dimensionless interaction-fidelity log ratio; U and V are selected-cost differences in mm. The four R comparisons are primary; U/V are secondary. Lower bounds are one-sided 95\%; intervals are two-sided 95\%.

\subsection{Reach Donor Exchange}

This table complements the Reach summary in Table 6 of the main text. The 1,792 evaluation states form 448 fixed four-state groups. Both transfer directions are evaluated separately and averaged within state. The two recipient-specific donor contrasts use 50,000 shared group-bootstrap draws; the primary test requires both one-sided 95\% lower bounds to exceed zero.

\begin{table}[tbp]
\centering
\footnotesize
\setlength{\tabcolsep}{3.5pt}
\renewcommand{\arraystretch}{1.13}
\begin{tabular}{@{}>{\raggedright\arraybackslash}p{0.13000\dimexpr\linewidth-10\tabcolsep\relax}>{\raggedright\arraybackslash}p{0.22000\dimexpr\linewidth-10\tabcolsep\relax}>{\raggedright\arraybackslash}p{0.22000\dimexpr\linewidth-10\tabcolsep\relax}>{\raggedright\arraybackslash}p{0.10000\dimexpr\linewidth-10\tabcolsep\relax}>{\raggedright\arraybackslash}p{0.15000\dimexpr\linewidth-10\tabcolsep\relax}>{\raggedright\arraybackslash}p{0.18000\dimexpr\linewidth-10\tabcolsep\relax}@{}}
\toprule
\textbf{Recipient} & \(G_{r \leftarrow J}\) & \(G_{r \leftarrow D}\) & \(\Delta_{r}\) & \textbf{One-sided 95\% lower} & \textbf{Two-sided 95\% interval} \\
\midrule
JEPA & 1.228 [0.968, 1.487] & \ensuremath{-}0.374 [\ensuremath{-}0.601, \ensuremath{-}0.145] & 1.602 & 1.386 & [1.345, 1.861] \\
DINO & 1.118 [0.862, 1.372] & \ensuremath{-}0.012 [\ensuremath{-}0.250, 0.225] & 1.130 & 0.923 & [0.885, 1.376] \\
\bottomrule
\end{tabular}
\caption{Fresh Reach cross-model transported-interaction attribution on 1,792 states.}\label{tab:C.3}
\end{table}

\(\mathbf{G}_{\mathbf{r}\mathbf{\leftarrow}\mathbf{d}}\) is the selected-cost gain over the fixed recipient BASE in mm. The registered primary contrast is \(\bm{\Delta}_{\mathbf{r}}\mathbf{=}\mathbf{G}_{\mathbf{r}\mathbf{\leftarrow}\mathbf{J}}\mathbf{-}\mathbf{G}_{\mathbf{r}\mathbf{\leftarrow}\mathbf{D}}\); positive values favor the JEPA-derived donor. Brackets for \(\mathbf{G}\) are two-sided 95\% intervals.

\subsection{Reach Score-Space Controls}

These analyses reuse the donor-exchange sample: 1,792 states, 448 four-state groups, two transfer directions, and the original K=16 candidates. Fusion, projection, and residual controls were designed in sequence after earlier results had been inspected. Each analysis fixed its rules before computing its new arms; all three are post-hoc comparisons on the same cohort.

\begin{table}[tbp]
\centering
\small
\setlength{\tabcolsep}{3.5pt}
\renewcommand{\arraystretch}{1.13}
\begin{tabular}{@{}>{\raggedright\arraybackslash}p{0.14000\dimexpr\linewidth-6\tabcolsep\relax}>{\raggedright\arraybackslash}p{0.13000\dimexpr\linewidth-6\tabcolsep\relax}>{\raggedright\arraybackslash}p{0.36500\dimexpr\linewidth-6\tabcolsep\relax}>{\raggedright\arraybackslash}p{0.36500\dimexpr\linewidth-6\tabcolsep\relax}@{}}
\toprule
\textbf{Recipient} & \textbf{Donor} & \textbf{Delete residual} & \textbf{Random residual} \\
\midrule
JEPA & JEPA & 1.547 [1.190, 1.912] & 1.939 [1.620, 2.259] \\
JEPA & DINO & \ensuremath{-}0.204 [-0.509, 0.096] & 0.173 [-0.083, 0.434] \\
DINO & JEPA & 1.470 [1.109, 1.831] & 1.934 [1.620, 2.249] \\
DINO & DINO & 0.109 [-0.216, 0.432] & 0.567 [0.291, 0.844] \\
\bottomrule
\end{tabular}
\caption{The JEPA residual direction contributes on both recipients.}\label{tab:C.4}
\end{table}

Post-hoc controls on the original 1,792 Reach states. Entries are mean control-minus-full-interaction selected costs in mm [99.375\% intervals, adjusted over eight comparisons]; positive values favor the full interaction.

\textbf{Ordinary fusion and geometric projection.}

For donor \(d\), let \(v_{P}\) and \(v_{E}\) be its centered native P and E score vectors on the recipient's physical candidate menu, and let \(\rho_{r}\) be the recipient's native-interaction RMS. Ordinary fusion uses

\stepcounter{equation}\begin{equation}
s_F=f_{\mathrm{BASE}}+\rho_r\left(v_F/\operatorname{RMS}(v_F)\right),\qquad F\in\{P,E\}.\tag{C.1}\label{eq:C.1}
\end{equation}

Both signs and the external coefficient are fixed at +1. The \emph{E} scores come from the original executed-endpoint score records. To project the transported \emph{x}, we form a matrix from the unit-RMS vectors \emph{v\textsubscript{P}}, \emph{v\textsubscript{E}} and retain singular vectors above the relative cutoff 10\textsuperscript{\ensuremath{-}10}. All menus have rank two. Writing \emph{Q\textsubscript{d}} for this orthonormal basis, \emph{x}\textsubscript{\ensuremath{\parallel}} = \emph{Q\textsubscript{d}Q\textsubscript{d}}\textsuperscript{\ensuremath{\top}}(\emph{x} \ensuremath{-} \emph{\ensuremath{\bar{x}}}\textbf{1}) and \emph{x}\textsubscript{\ensuremath{\perp}} = \emph{x} \ensuremath{-} \emph{\ensuremath{\bar{x}}}\textbf{1} \ensuremath{-} \emph{x}\textsubscript{\ensuremath{\parallel}}. The RMS-matched projection control uses \emph{f}\textsubscript{BASE} + \emph{\ensuremath{\rho}\textsubscript{r}} \emph{x}\textsubscript{\ensuremath{\parallel}} / RMS(\emph{x}\textsubscript{\ensuremath{\parallel}}). It selects the direction closest to \emph{x} in score space; its coefficients depend on \emph{x}, rather than being optimized for task cost.

\begin{table}[tbp]
\centering
\small
\setlength{\tabcolsep}{3.5pt}
\renewcommand{\arraystretch}{1.13}
\begin{tabular}{@{}>{\raggedright\arraybackslash}p{0.15000\dimexpr\linewidth-8\tabcolsep\relax}>{\raggedright\arraybackslash}p{0.10000\dimexpr\linewidth-8\tabcolsep\relax}>{\raggedright\arraybackslash}p{0.25000\dimexpr\linewidth-8\tabcolsep\relax}>{\raggedright\arraybackslash}p{0.25000\dimexpr\linewidth-8\tabcolsep\relax}>{\raggedright\arraybackslash}p{0.25000\dimexpr\linewidth-8\tabcolsep\relax}@{}}
\toprule
\textbf{Recipient} & \textbf{Donor} & \textbf{P-score fusion} & \textbf{E-score fusion} & \textbf{Rescaled projection} \\
\midrule
JEPA & JEPA & 0.495 [0.175, 0.818] & 0.084 [-0.274, 0.448] & 2.183 [1.813, 2.554] \\
JEPA & DINO & \ensuremath{-}0.736 [-1.039, -0.436] & \ensuremath{-}1.509 [-1.822, -1.187] & 0.218 [-0.082, 0.519] \\
DINO & JEPA & 0.568 [0.241, 0.898] & 0.177 [-0.174, 0.526] & 2.111 [1.772, 2.455] \\
DINO & DINO & \ensuremath{-}0.308 [-0.585, -0.031] & \ensuremath{-}0.962 [-1.260, -0.665] & 0.428 [0.117, 0.742] \\
\bottomrule
\end{tabular}
\caption{Complete post-hoc fusion and projection comparisons.}\label{tab:C.5}
\end{table}

Entries are mean control-minus-full-interaction cost in mm [adjusted interval]. Positive favors the full interaction; negative favors the alternative score. Fusion intervals adjust eight comparisons (99.375\% each); projection intervals adjust four (98.75\% each).

\begin{table}[tbp]
\centering
\footnotesize
\setlength{\tabcolsep}{3.5pt}
\renewcommand{\arraystretch}{1.13}
\begin{tabular}{@{}>{\raggedright\arraybackslash}p{0.14000\dimexpr\linewidth-16\tabcolsep\relax}>{\raggedright\arraybackslash}p{0.10000\dimexpr\linewidth-16\tabcolsep\relax}>{\raggedright\arraybackslash}p{0.11000\dimexpr\linewidth-16\tabcolsep\relax}>{\raggedright\arraybackslash}p{0.10000\dimexpr\linewidth-16\tabcolsep\relax}>{\raggedright\arraybackslash}p{0.11000\dimexpr\linewidth-16\tabcolsep\relax}>{\raggedright\arraybackslash}p{0.11000\dimexpr\linewidth-16\tabcolsep\relax}>{\raggedright\arraybackslash}p{0.11000\dimexpr\linewidth-16\tabcolsep\relax}>{\raggedright\arraybackslash}p{0.11000\dimexpr\linewidth-16\tabcolsep\relax}>{\raggedright\arraybackslash}p{0.11000\dimexpr\linewidth-16\tabcolsep\relax}@{}}
\toprule
\textbf{Recipient} & \textbf{Donor} & \textbf{BASE} & \textbf{Full} & \textbf{P fusion} & \textbf{E fusion} & \textbf{Projection} & \textbf{Deletion} & \textbf{Random} \\
\midrule
JEPA & JEPA & 64.763 & 63.535 & 64.030 & 63.618 & 65.718 & 65.082 & 65.473 \\
JEPA & DINO & 64.763 & 65.137 & 64.401 & 63.627 & 65.355 & 64.932 & 65.310 \\
DINO & JEPA & 63.793 & 62.676 & 63.244 & 62.853 & 64.787 & 64.146 & 64.610 \\
DINO & DINO & 63.793 & 63.805 & 63.497 & 62.843 & 64.234 & 63.915 & 64.373 \\
\bottomrule
\end{tabular}
\caption{Mean selected physical costs in mm on the same Reach sample}\label{tab:C.6}
\end{table}

For each control we average its paired cost difference across transfer directions within state, then within the original four-state groups. We use 50,000 common group-bootstrap draws.

\subsection{Prespecified residual confirmation on new Reach states}

The four primary residual contrasts are summarized in Table 7 of the main text; the full eight-comparison family is reported here. The confirmation uses 2,048 separately collected Reach states in 512 four-state groups, two K=16 menus per state, and the same released model configurations. The earlier 1,792-state cohort supplied the hypothesis and control design.

\begin{table}[tbp]
\centering
\small
\setlength{\tabcolsep}{3.5pt}
\renewcommand{\arraystretch}{1.13}
\begin{tabular}{@{}>{\raggedright\arraybackslash}p{0.14000\dimexpr\linewidth-6\tabcolsep\relax}>{\raggedright\arraybackslash}p{0.13000\dimexpr\linewidth-6\tabcolsep\relax}>{\raggedright\arraybackslash}p{0.36500\dimexpr\linewidth-6\tabcolsep\relax}>{\raggedright\arraybackslash}p{0.36500\dimexpr\linewidth-6\tabcolsep\relax}@{}}
\toprule
\textbf{Recipient} & \textbf{Donor} & \textbf{Delete residual} & \textbf{Random residual} \\
\midrule
JEPA & JEPA & 1.559 [1.207, 1.903] & 1.950 [1.641, 2.254] \\
JEPA & DINO & \ensuremath{-}0.246 [-0.556, 0.072] & 0.184 [-0.082, 0.455] \\
DINO & JEPA & 1.449 [1.121, 1.772] & 2.000 [1.710, 2.288] \\
DINO & DINO & 0.004 [-0.316, 0.323] & 0.576 [0.298, 0.848] \\
\bottomrule
\end{tabular}
\caption{All residual comparisons on the 2,048-state confirmation cohort.}\label{tab:C.7}
\end{table}

Entries are mean control-minus-full cost in mm [two-sided 99.375\% interval, adjusted over eight comparisons]. These intervals are distinct from the four primary one-sided bounds in Table 7 of the main text.

\begin{table}[tbp]
\centering
\small
\setlength{\tabcolsep}{3.5pt}
\renewcommand{\arraystretch}{1.13}
\begin{tabular}{@{}>{\raggedright\arraybackslash}p{0.15000\dimexpr\linewidth-8\tabcolsep\relax}>{\raggedright\arraybackslash}p{0.10000\dimexpr\linewidth-8\tabcolsep\relax}>{\raggedright\arraybackslash}p{0.25000\dimexpr\linewidth-8\tabcolsep\relax}>{\raggedright\arraybackslash}p{0.25000\dimexpr\linewidth-8\tabcolsep\relax}>{\raggedright\arraybackslash}p{0.25000\dimexpr\linewidth-8\tabcolsep\relax}@{}}
\toprule
\textbf{Recipient} & \textbf{Donor} & \textbf{P-score fusion} & \textbf{E-score fusion} & \textbf{Rescaled projection} \\
\midrule
JEPA & JEPA & 0.398 [0.189, 0.603] & 0.000 [-0.240, 0.237] & 2.171 [1.907, 2.440] \\
JEPA & DINO & \ensuremath{-}0.887 [-1.097, -0.678] & \ensuremath{-}1.417 [-1.635, -1.200] & 0.216 [-0.020, 0.453] \\
DINO & JEPA & 0.502 [0.284, 0.716] & 0.064 [-0.182, 0.307] & 2.043 [1.793, 2.293] \\
DINO & DINO & \ensuremath{-}0.408 [-0.611, -0.207] & \ensuremath{-}1.006 [-1.222, -0.790] & 0.258 [0.017, 0.497] \\
\bottomrule
\end{tabular}
\caption{Secondary scoring alternatives on the new Reach cohort.}\label{tab:C.8}
\end{table}

Entries are mean control-minus-full cost in mm [pointwise two-sided 95\% interval]. Positive favors the complete interaction; negative favors the alternative.

For context, mean BASE costs are 64.704 and 64.009 mm on the JEPA and DINO recipients. Full JEPA-donor interactions yield 63.650 and 62.816 mm; full DINO-donor interactions yield 65.207 and 63.942 mm. Direct native P costs are 63.301/63.917 mm and direct native E costs are 62.110/62.379 mm; the shared sampled-menu oracle is 53.628 mm.

\FloatBarrier
\setcounter{table}{0}\renewcommand{\thetable}{D.\arabic{table}}
\section{Additional fixed-menu diagnostics}

\subsection{Selection Breadth and Endpoint Source}

The submenu analysis below supports the statement in Section 5.2 that Appendix B reports the submenu trend, and extends the candidate-count result illustrated in Figure 8 of the main text.

Candidate breadth offers a controlled way to test whether existing score-ordering differences become more consequential as more actions become selectable. After development on a separate panel, a confirmation was frozen on 640 fresh MetaWorld Push states. Each state supplies two K16 menus, one centered on closed-loop expert actions and one on a frozen open-loop state/goal construction. P and E select among identical subsets of size \(K \in \{ 2,4,8,16\}\). Every subset receives equal weight. Increasing K changes neither the candidate trajectories nor their predictions, encodings, goals, or scores.

Let \({\overline{R}}_{S}(K)\) average raw regret over submenus and then equally over the two generators within each state. The prespecified contrasts are

\stepcounter{equation}\begin{equation}
D(K) = {\overline{R}}_{E}(K) - {\overline{R}}_{P}(K),\qquad B = D(16),\qquad A = D(16) - D(2).\tag{D.1}\label{eq:D.1}
\end{equation}

Both B and A must have positive one-sided 95\% lower bounds in both models for the joint claim. All contrasts use the same 50,000 state-level resamples. Table D.1 reports the result and Figure 8 traces it across submenu size: the P advantage is positive at K16 and grows from K2 for both models under the specified generator average.

\begin{table}[tbp]
\centering
\small
\setlength{\tabcolsep}{3.5pt}
\renewcommand{\arraystretch}{1.13}
\begin{tabular}{@{}>{\raggedright\arraybackslash}p{0.12000\dimexpr\linewidth-8\tabcolsep\relax}>{\raggedright\arraybackslash}p{0.21000\dimexpr\linewidth-8\tabcolsep\relax}>{\raggedright\arraybackslash}p{0.13000\dimexpr\linewidth-8\tabcolsep\relax}>{\raggedright\arraybackslash}p{0.22000\dimexpr\linewidth-8\tabcolsep\relax}>{\raggedright\arraybackslash}p{0.32000\dimexpr\linewidth-8\tabcolsep\relax}@{}}
\toprule
\textbf{Model} & \textbf{Contrast} & \textbf{Mean} & \textbf{95\% lower bound} & \textbf{95\% interval} \\
\midrule
JEPA & \(B = D(16)\) & 1.460 & 1.049 & [0.971, 1.946] \\
JEPA & \(A = D(16) - D(2)\) & 1.098 & 0.710 & [0.636, 1.559] \\
DINO & \(B = D(16)\) & 1.009 & 0.612 & [0.536, 1.482] \\
DINO & \(A = D(16) - D(2)\) & 0.790 & 0.412 & [0.340, 1.241] \\
\bottomrule
\end{tabular}
\caption{Fresh source-by-selection confirmation on 640 Push states.}\label{tab:D.1}
\end{table}

All values are mm. The four prespecified one-sided bounds are positive.

At K16, P/E regrets are 3.855/5.315 mm for JEPA and 3.885/4.894 mm for DINO. The shared menu oracle remains 126.437 mm from the task target, locating the gain in local candidate selection. The finite-menu selection calculation explains how an existing rank difference is amplified. On a tie-free menu of m candidates, let JS(r) be the task cost of the candidate placed at score rank r by source S. Its probability of winning a uniform size-K subset is

\stepcounter{equation}\begin{equation}
w_{m,K}(r) = \frac{\binom{m - r}{K - 1}}{\binom{m}{K}},\qquad D_{s}(K) = \sum_{r = 1}^{m}w_{m,K}(r)\left\lbrack J_{E}(r) - J_{P}(r) \right\rbrack.\tag{D.2}\label{eq:D.2}
\end{equation}

At K16, only rank 1 matters. In a descriptive decomposition, rank 1 contributes 1.277 mm and 0.883 mm to the JEPA/DINO amplification, offset by negative contributions from the remaining ranks. The rank-1 contribution equals 0.875B.

\subsection{Source-specific readouts}

The native source comparison leaves an important question open: is the executed encoding uninformative, or is the retained scorer poorly matched to that source? We test how source-specific task-coordinate readouts affect comparisons between predicted and executed features. The heads were trained on 256 development states and evaluated as six selectors on 512 previously untouched states.

\begin{table}[tbp]
\centering
\small
\setlength{\tabcolsep}{3.5pt}
\renewcommand{\arraystretch}{1.13}
\begin{tabular}{@{}>{\raggedright\arraybackslash}p{0.42000\dimexpr\linewidth-8\tabcolsep\relax}>{\raggedright\arraybackslash}p{0.14500\dimexpr\linewidth-8\tabcolsep\relax}>{\raggedright\arraybackslash}p{0.14500\dimexpr\linewidth-8\tabcolsep\relax}>{\raggedright\arraybackslash}p{0.14500\dimexpr\linewidth-8\tabcolsep\relax}>{\raggedright\arraybackslash}p{0.14500\dimexpr\linewidth-8\tabcolsep\relax}@{}}
\toprule
\textbf{Scorer} & \textbf{JEPA P} & \textbf{JEPA E} & \textbf{DINO P} & \textbf{DINO E} \\
\midrule
Native & 2.733 & 4.230 & 3.153 & 3.736 \\
E-trained coordinate readout & 3.778 & 0.850 & 2.314 & 0.759 \\
P-trained coordinate readout & 1.319 & 14.212 & 1.225 & 12.426 \\
\bottomrule
\end{tabular}
\caption{Source/readout comparison on 512 Push evaluation states: mean raw regret, mm.}\label{tab:D.2}
\end{table}

Both source-specific heads use actual future object coordinates as training labels. The ordering reverses with the readout's training source: an E-trained head favors executed encodings, whereas a P-trained head strongly favors predictions. Endpoint ordering depends jointly on the feature source and the trained readout.

\FloatBarrier
\setcounter{table}{0}\renewcommand{\thetable}{E.\arabic{table}}
\section{Construction, observation, and inference details}

The resampling and tie rules below apply to the studies summarized in Table 3 of Section 3.4.

\subsection{Benchmark menus and comparator information}

The five-profile family evaluates JEPA-WM and DINO-WM on PushT and Wall, and LeWM on PushT. PushT uses the released implementation associated with Diffusion Policy (Chi et al., 2023); Wall uses the released fixed-wall planning environment. Each task has 256 reset states shared by its models. PushT plans span five model steps, or 25 low-level controls, with cost 1\ensuremath{-}coverage and materiality 0.02. Wall uses six steps, terminal goal distance, and materiality 0.5.

The separate MetaWorld Push family uses 256 final states after a 64-state development pool, 25 warm-up controls, local expert-centered plans, object-to-target distance, and materiality 0.005 m. The released predictor uses RGB images and four proprioceptive entries, while the state-plus-action comparator uses the 39-dimensional simulator observation.

Sample qualification requires finite, distinct candidates, reset/replay identity, a true-cost oracle with zero within-menu regret, normalized material-winner entropy at least 0.80, dominated-index fraction at most 0.25, held-out index/source-only top-1 at most 0.25, material-pair rate at least 0.25, and mean material-winner-set size at most four of sixteen. Panels are admitted by the fixed qualification rule before model evaluation.

The benchmark's nearest-neighbor comparators use k=5, development-only standardization, squared Euclidean distance, and inclusion of boundary ties. An unseen source receives the frozen development grand-mean cost. All fallbacks and scaling transforms are determined from development data.

\subsection{Bootstrap and tie contracts}

The five-profile benchmark uses 10,000 state resamples: one-sided 99\% lower bounds for B1/B3 and two-sided 99\% intervals for B2/B4. The two-profile MetaWorld family uses 97.5\% counterparts. Bonferroni adjustment is applied separately within each specified profile family. B3 requires both comparator lifts to be supported.

The fresh Push source-by-breadth study uses 50,000 common draws. Generators are averaged with weights one half inside each state before resampling. The primary K values are 2, 4, 8, and 16; the all-integer reconstruction describes the broader trend. Every uniform K-subset has equal mass, and the full K16 candidate scores remain fixed as K changes.

In the benchmark and offline interaction studies, native ties within absolute tolerance \(10^{- 12}\) share selection mass. The closed-loop controller resolves an exact minimum tie by the first row in iteration-major, candidate-major order. The planning-time reranker studies use their own frozen rule: candidates within \(10^{- 12}\) of the minimum are resolved by the lexicographically smallest candidate identity.

\FloatBarrier
\setcounter{table}{0}\renewcommand{\thetable}{F.\arabic{table}}
\section{Harm prediction: design and verification}

These analyses supplement the main harm-prediction results in Table 8 of the main text and follow the definitions in Section 4.4 and the evaluation protocol in Section 5.5.

\subsection{Frozen harm predictors}

\textbf{Proposal contexts.}

Each state supplies three menus of \(K = 16\) candidate sequences around a common action center. Candidate perturbations are parameterized by five four-dimensional blocks, a 20-dimensional construction space. The diffuse context \(A_{0}\) contains independent Rademacher perturbations with RMS 0.1. The shifted context \(A_{1}\) has a shared Rademacher shift \(q\) with RMS 0.05, and eight paired directions \(q + \eta_{j},q - \eta_{j}\). Each \(\eta_{j}\) is a Rademacher vector projected orthogonally to \(q\) and rescaled to RMS \(\sqrt{{0.1}^{2} - {0.05}^{2}}\), so every \(A_{1}\) perturbation also has RMS 0.1. The recipient menu \(B\) is an independently generated diffuse menu. Each perturbation block is repeated over five low-level controls \(u_{t} \in \mathbb{R}^{4}\). This specifies the first 25 entries of a 50-control carrier; the remaining entries equal the shared center and receive zero perturbation. The center itself may vary within each five-control block. Both prediction and physical evaluation use only the first 25 controls. After release normalization, each consecutive group of five controls is concatenated into a 20-dimensional model input \(a_{h}\), \(h = 1,\ldots,5\). Thus the H5 predicted endpoint P, encoded executed endpoint E, and physical task cost J all refer to the endpoint after control 25. A single coordinatewise projection of the center keeps the union of all three menus in \(\lbrack - 1,1\rbrack\) without clipping individual candidates. The contexts isolate proposal geometry at a matched candidate count and perturbation RMS. Interaction matching uses the uncentered RMS \(\sqrt{K^{- 1}\sum_{i}^{}x_{i}^{2}}\), whereas the predictor feature below explicitly centers \(x\).

\textbf{Features and ties.}

For recipient candidate \(i\), let \(f_{BASE,i} = f_{P}(i) - x_{native,i}\) and let \(x_{i}\) be the same-state interaction transported from \(A_{0}\) or \(A_{1}\), after matching its RMS to the native interaction. Define \(s_{i}(\alpha) = f_{BASE,i} + \alpha x_{i}\) and

\emph{W}(\emph{\ensuremath{\alpha}}) = \{\emph{i} : \emph{s\textsubscript{i}}(\emph{\ensuremath{\alpha}}) \ensuremath{\leq} min\emph{\textsubscript{j}} \emph{s\textsubscript{j}}(\emph{\ensuremath{\alpha}}) + 10\textsuperscript{\ensuremath{-}12}\}.

Selected simulator cost averages uniformly across this tied winner set. Let \(\gamma\) be the smallest strictly positive difference \(f_{BASE,i} - \min_{j}f_{BASE,j}\) exceeding \(10^{- 12}\), setting \(\gamma = 0\) when no such difference exists, and let \(r = \sqrt{K^{- 1}\sum_{i}^{}\left( x_{i} - \overline{x} \right)^{2}}\). The three baseline features are \(\log(1 + \gamma)\), \(\log(1 + r)\), and \(\log(\gamma/r)\). For the switch summaries, collect the finite pairwise equality points \(\left( f_{BASE,j} - f_{BASE,i} \right)/\left( x_{i} - x_{j} \right)\) strictly inside \((0,1)\), add 0 and 1, and sort the distinct values as \(0 = t_{0} < \cdots < t_{L} = 1\). On each open interval, define the midpoint winner set

\(V_{\mathit{l}} = W\left( \frac{t_{\mathit{l}} + t_{\mathit{l}\text{+}1}}{2} \right),\qquad\mathit{l =}0,\ldots,L - 1,\)

and the change-index set \emph{I} = \{\emph{l} \ensuremath{\in} \{1, \ldots{}, \emph{L} \ensuremath{-} 1\} : \emph{V\textsubscript{l}} \ensuremath{\neq} \emph{V\textsubscript{l\ensuremath{-}1}}\}. Here \emph{t\textsubscript{min I}} = min\emph{\textsubscript{l \ensuremath{\in} I}} \emph{t\textsubscript{l}}; rows where \emph{\ensuremath{\alpha}}\textsubscript{first} is undefined (no intermediate switch) are excluded from the regression as ineligible, consistent with the finite-feature eligibility condition in Section 4.4. In Equation (F.3), \emph{G}\textsubscript{final} uses signed score differences (parentheses, not absolute values). The four added features are

\stepcounter{equation}\begin{equation}
\alpha_{first} = \left\{ \begin{matrix}
0, & V_{0} \neq W(0), \\
t_{\min\mathcal{I}}, & V_{0} = W(0),\ \mathcal{I \neq \varnothing,} \\
\text{undefined}, & \text{otherwise},
\end{matrix} \right.\ \tag{F.1}\label{eq:F.1}
\end{equation}
\stepcounter{equation}\begin{equation}
N_{switch} = \left| \mathcal{I} \right|,\tag{F.2}\label{eq:F.2}
\end{equation}
\stepcounter{equation}\begin{equation}
G_{final} = \frac{1}{\left| W(0) \right|}\sum_{i \in W(0)}^{}\left( f_{BASE,i} + x_{i} \right) - \min_{i}\left( f_{BASE,i} + x_{i} \right),\tag{F.3}\label{eq:F.3}
\end{equation}
\stepcounter{equation}\begin{equation}
A_{x} = \frac{\left| W(0) \right|^{- 1}\sum_{i \in W(0)}^{}x_{i} - \left| W(1) \right|^{- 1}\sum_{i \in W(1)}^{}x_{i}}{r}.\tag{F.4}\label{eq:F.4}
\end{equation}

\textbf{Development and frozen evaluation.}

The predictors were developed on 512 distinct states in 128 four-state groups. A fixed five-fold split assigns complete groups by a deterministic hash modulo five; out-of-fold comparisons precede the final fit. Separate models are fit for each model/context profile. Features are standardized by the training mean and population standard deviation, with zero scales set to one. Logistic regression minimizes the sum of binary log losses plus \(\frac{1}{2}\sum_{j > 0}^{}\beta_{j}^{2}\); the intercept is unpenalized. Newton updates run for at most 100 iterations, stopping when the largest coefficient change is at most \(10^{- 12}\). The final fit uses all eligible development rows, and its coefficients, means, scales, and risk thresholds are fixed before fresh evaluation. A high-risk prediction is \(p \geq t\), where \(t\) is the development predictions' 75th percentile using linear interpolation.

\subsection{Feature Comparisons and Physical Severity}

Development-only fits on the opened confirmation cohort. To separate endpoint relationships from intermediate switching, we conduct a post-hoc comparison on the already opened 3,264-state cohort. Every new fit uses only the original 512 development states, with the same eligibility mask, standardization, unpenalized intercept, and fixed ridge penalty. The six predictors are: a constant equal to development harm prevalence; the original three-feature margin/RMS model; that model plus (\(G_{final}\),\(A_{x}\)); that model plus \(\left( \alpha_{first},N_{switch} \right)\); the original seven-feature model; and a fixed quadratic expansion of the three baseline features. As these comparisons were designed after the original cohort had been evaluated, they are reported as post-hoc analyses.

\begin{table}[tbp]
\centering
\footnotesize
\setlength{\tabcolsep}{3.5pt}
\renewcommand{\arraystretch}{1.13}
\begin{tabular}{@{}>{\raggedright\arraybackslash}p{0.38000\dimexpr\linewidth-10\tabcolsep\relax}>{\raggedright\arraybackslash}p{0.06000\dimexpr\linewidth-10\tabcolsep\relax}>{\raggedright\arraybackslash}p{0.14000\dimexpr\linewidth-10\tabcolsep\relax}>{\raggedright\arraybackslash}p{0.14000\dimexpr\linewidth-10\tabcolsep\relax}>{\raggedright\arraybackslash}p{0.14000\dimexpr\linewidth-10\tabcolsep\relax}>{\raggedright\arraybackslash}p{0.14000\dimexpr\linewidth-10\tabcolsep\relax}@{}}
\toprule
\textbf{Predictor} & \emph{\textbf{p}} & \textbf{JEPA} \(A_{0}\) & \textbf{JEPA} \(A_{1}\) & \textbf{DINO} \(A_{0}\) & \textbf{DINO} \(A_{1}\) \\
\midrule
Constant & 0 & 0.623626 & 0.632925 & 0.592795 & 0.617830 \\
Margin/RMS (original) & 3 & 0.625726 & 0.636606 & 0.603525 & 0.634347 \\
Margin/RMS + endpoints & 5 & 0.581190 & 0.596406 & 0.583577 & 0.619765 \\
Margin/RMS + switches & 5 & 0.605814 & 0.618062 & 0.594838 & 0.628511 \\
Full (original) & 7 & 0.580238 & 0.595724 & 0.584518 & 0.620358 \\
Quadratic margin/RMS & 9 & 0.625616 & 0.640057 & 0.605553 & 0.644116 \\
\bottomrule
\end{tabular}
\caption{Which score summaries predict harm?\newline Post-hoc comparison on identical eligible decisions.}\label{tab:F.1}
\end{table}

Entries are log loss averaged equally over the 815 nonempty groups per profile (lower is better); p counts covariates. All fits use development data. The original three- and seven-feature models retain their frozen parameters.

\begin{table}[tbp]
\centering
\small
\setlength{\tabcolsep}{3.5pt}
\renewcommand{\arraystretch}{1.13}
\begin{tabular}{@{}>{\raggedright\arraybackslash}p{0.19000\dimexpr\linewidth-4\tabcolsep\relax}>{\raggedright\arraybackslash}p{0.38000\dimexpr\linewidth-4\tabcolsep\relax}>{\raggedright\arraybackslash}p{0.43000\dimexpr\linewidth-4\tabcolsep\relax}@{}}
\toprule
\textbf{Profile} & \textbf{Group-mean loss difference} & \textbf{Two-sided 95\% interval} \\
\midrule
JEPA \(A_{0}\) & +0.000952 & [\ensuremath{-}0.002679, 0.004616] \\
JEPA \(A_{1}\) & +0.000682 & [\ensuremath{-}0.000714, 0.002067] \\
DINO \(A_{0}\) & \ensuremath{-}0.000941 & [\ensuremath{-}0.002732, 0.000869] \\
DINO \(A_{1}\) & \ensuremath{-}0.000593 & [\ensuremath{-}0.001589, 0.000421] \\
\bottomrule
\end{tabular}
\caption{Post-hoc paired comparison of the full model with the endpoint model.}\label{tab:F.2}
\end{table}

Positive differences favor the full model. All four intervals span zero, leaving the incremental effect of intermediate switching features unresolved.

Magnitude of physical damage at frozen risk thresholds. Let \(\delta J_{s} = J_{s}(W(1)) - J_{s}(W(0))\), positive for damage and negative for improvement, and let \(d_{s} = \max(\delta J_{s},0)\). The severity analysis retains the original seven-feature predictor's development thresholds and includes all score-eligible changed decisions.

\begin{table}[tbp]
\centering
\footnotesize
\setlength{\tabcolsep}{3.5pt}
\renewcommand{\arraystretch}{1.13}
\begin{tabular}{@{}>{\raggedright\arraybackslash}p{0.14000\dimexpr\linewidth-14\tabcolsep\relax}>{\raggedright\arraybackslash}p{0.10000\dimexpr\linewidth-14\tabcolsep\relax}>{\raggedright\arraybackslash}p{0.09000\dimexpr\linewidth-14\tabcolsep\relax}>{\raggedright\arraybackslash}p{0.13000\dimexpr\linewidth-14\tabcolsep\relax}>{\raggedright\arraybackslash}p{0.13000\dimexpr\linewidth-14\tabcolsep\relax}>{\raggedright\arraybackslash}p{0.13000\dimexpr\linewidth-14\tabcolsep\relax}>{\raggedright\arraybackslash}p{0.13000\dimexpr\linewidth-14\tabcolsep\relax}>{\raggedright\arraybackslash}p{0.15000\dimexpr\linewidth-14\tabcolsep\relax}@{}}
\toprule
\textbf{Profile} & \textbf{Risk} & \(n\) & \textbf{Harm (\%)} & \(\overline{\delta J}\) & \(\overline{d}\) & \(d_{0.95}\) & \textbf{Worst 5\%} \\
\midrule
JEPA \(A_{0}\) & High & 669 & 47.83 & \ensuremath{-}0.048 & 4.063 & 18.955 & 27.659 \\
 & Rest & 2005 & 25.99 & \ensuremath{-}5.099 & 1.751 & 10.210 & 19.579 \\
JEPA \(A_{1}\) & High & 605 & 47.27 & \ensuremath{-}0.284 & 3.539 & 15.803 & 22.076 \\
 & Rest & 1988 & 28.67 & \ensuremath{-}4.433 & 2.219 & 13.113 & 21.564 \\
DINO \(A_{0}\) & High & 632 & 37.50 & \ensuremath{-}2.063 & 3.451 & 18.345 & 28.566 \\
 & Rest & 1947 & 25.22 & \ensuremath{-}5.093 & 1.918 & 12.105 & 21.619 \\
DINO \(A_{1}\) & High & 613 & 41.11 & \ensuremath{-}1.340 & 3.327 & 16.574 & 24.762 \\
 & Rest & 1906 & 28.12 & \ensuremath{-}4.547 & 2.285 & 13.337 & 23.481 \\
\bottomrule
\end{tabular}
\caption{Descriptive physical cost changes within the original frozen risk strata}\label{tab:F.3}
\end{table}

All cost columns are in mm; harm rates are percentages. \(\overline{\delta J} < 0\) indicates a net average improvement from MATCH. Positive-damage summaries include zeros from beneficial replacements.

\FloatBarrier
\noindent\textbf{Data Availability.} The separate numerical archive \texttt{FR-Score\_Data.zip} is not bundled with this article. It contains the numerical records, frozen reports, statistical settings, and scripts used to check the reported results. The README explains how to run \texttt{make verify} to compare the numerical tables with the saved reports and replay selected analyses without a GPU or simulator. The study records in \path{data/STUDIES.json} and \path{docs/PROVENANCE.md} identify the cohorts and distinguish original analyses from post hoc checks. The archive excludes original RGB archives, training datasets, pretrained weights, and full simulation trajectories. For researchers seeking to rerun the experiments, \path{docs/UPSTREAM_ASSETS.md} lists external sources and recorded versions. The supplement alone supports numerical verification but cannot regenerate the full experiments.

\noindent\textbf{Conflicts of Interest.} The author declares no conflicts of interest.

\end{document}